%% file: main.tex
\documentclass[]{fairmeta} 

\input{math_commands.tex}

\usepackage[utf8]{inputenc}  
\usepackage[T1]{fontenc}     
\usepackage{hyperref}        
\usepackage{url}             
\usepackage{booktabs}        
\usepackage{amsfonts}        
\usepackage{nicefrac}        
\usepackage{microtype}       
\usepackage{graphicx}
\usepackage{multicol}
\usepackage{multirow}
\usepackage{xspace}
\usepackage{wrapfig}
\usepackage{enumitem}
\usepackage[dvipsnames,table]{xcolor}
\usepackage{colortbl}
\usepackage{caption}
\usepackage{lmodern}
\DisableLigatures[-]{encoding = *, family = tt*} 
\usepackage{algorithm}
\usepackage{algorithmic}
\usepackage{subcaption}
\usepackage{pifont}
\usepackage{tikz}
\usepackage{tabularx}
\newcolumntype{R}{>{\raggedleft\arraybackslash}X}
\definecolor{lightblue}{RGB}{220,235,250}
\definecolor{lightgray}{gray}{0.91}
\definecolor{regioncap}{HTML}{E8EDF4}
\definecolor{regionrec}{HTML}{F4EDE1}

\definecolor{reallab-red}{RGB}{248,191,199}
\definecolor{reallab-blue}{RGB}{59,161,255}
\definecolor{reallab-green}{RGB}{157,207,127}
\definecolor{reallab-yellow}{RGB}{249,180,13}

\title{%
  \begin{minipage}[t]{0.95cm}\vspace{0pt}\includegraphics[height=0.80cm]{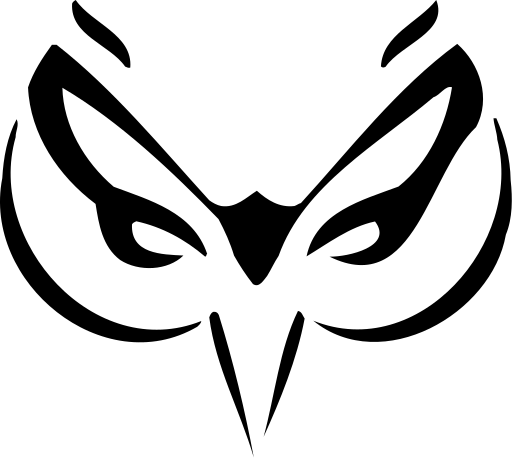}\end{minipage}%
  \hspace{0.3em}%
  \begin{minipage}[t]{\dimexpr\linewidth-1.22cm\relax}\vspace{0pt}\raggedright\fontsize{19pt}{22.5pt}\selectfont Ageval: Composable and Durable Framework for Evaluating Long-Running Agents\end{minipage}%
}

\author[1,\ast]{Junhao Zhuo}
\author[1,\ast]{Yuchen Yan}
\author[1]{Luhao Zhu}
\author[2]{Xinyin Ma}
\author[3]{Kaitao Song}
\author[1]{Xudong Cai}
\author[1]{Xinyu Dong}
\author[1]{Weiming Lu}
\author[1]{Jun Xiao}
\author[1]{Yueting Zhuang}
\author[1,\dagger]{Yongliang Shen}

\affiliation[1]{Zhejiang University}
\affiliation[2]{National University of Singapore}
\affiliation[3]{Apple}

\contribution[\ast]{Equal contribution}
\contribution[\dagger]{Corresponding author}

\abstract{
  As single-task agent runtimes stretch over hours, evaluation frameworks must support comparisons across models, harnesses, and environments under fixed tasks and grading criteria while persisting execution state to handle interruptions and enable process reuse. However, existing frameworks often couple interaction control flow to a specific harness or execution backend and retain only task-level outcomes, lacking synchronized persistence of interaction history and environment state. We propose \textbf{\emph{ageval}}, a composable and durable framework for evaluating long-running agents. For the coupling between control flow and execution backends, \emph{ageval} separates task logic, harnesses, execution environments, and model configurations via programmable task scripts and declarative plugin slots, validates component contracts and locks configurations before execution, and isolates reference materials during solving. For the lack of synchronized persistence of interaction history and environment state, \emph{ageval} pairs activity logs with file snapshots as runtime infrastructure supporting upper-layer interruption recovery, same-progress branching, and terminal-action replay, alongside an open-source Hub for tracing results and evidence. Experiments with seven frontier models across five benchmark categories show that model rankings and resource efficiency diverge markedly by task type, and archived trajectories reveal distinct dominant failure causes across models. On self-built long-horizon tasks with injected faults, interruption-recovery comparisons confirm the completion and cost gains of this infrastructure: at a 10\% request fault rate, completion reaches 75.6\% versus 33.3\% and 37.8\% for two from-scratch rerun baselines, and under fixed crash depths, paired token usage drops by 14.6\%--42.8\%.
}

\date{\today}
\metadata[Keywords]{Agent evaluation; Long-running tasks;\newline Composable evaluation framework; Durable execution}
\metadata[Leaderboard]{\url{https://ageval.zjureal.com/leaderboard}}
\metadata[Code]{\url{https://github.com/ZJU-REAL/ageval}}

\begin{document}
\maketitle

\input{sections/introduction}
\input{sections/related}
\input{sections/method}
\input{sections/experiments}
\input{sections/limitations}
\input{sections/conclusion}

\bibliography{main,custom}
\bibliographystyle{main}

\clearpage
\appendix
\input{sections/appendix}

\end{document}

%% file: math_commands.tex
\usepackage{amsmath,amsfonts,bm}

\def\eqref#1{equation~\ref{#1}}

\def\1{\bm{1}}

\DeclareMathAlphabet{\mathsfit}{\encodingdefault}{\sfdefault}{m}{sl}
\SetMathAlphabet{\mathsfit}{bold}{\encodingdefault}{\sfdefault}{bx}{n}



%% file: sections/introduction.tex
\section{Introduction}
\label{sec:introduction}
Agent evaluation measures whether a system composed of a model and a harness can complete tasks using tools and an execution environment. The model generates decisions and responses, the harness manages the interaction loop and tool calls, and the environment supplies the resources required to execute actions. Terminal operations \citep{terminalbench}, tool dialogue \citep{taubench}, software engineering \citep{swebench}, and multi-agent collaboration \citep{multiagentbench} each impose distinct interaction logic and grading criteria. To conduct fair comparisons across models, harnesses, or environments, an evaluation framework must hold task logic and grading criteria fixed while swapping components. At the same time, as single-task agent runtimes extend to hours or even days \citep{long-running-agents}, jointly persisting execution state becomes critical for handling interruptions, controlling rerun overhead, and supporting process reuse. For example, Terminal-Bench 4.0 sets a per-task timeout of 8 hours \citep{terminalbench-four}.

Existing evaluation frameworks have explored complementary paths toward task reuse and state persistence. For component reuse, Harbor \citep{harbor} migrates existing benchmarks through standard task directories and adapters. AgentCompass \citep{agentcompass} separates harness, environment, and model configurations and validates compatibility before execution. Inspect AI \citep{inspect} and EvalScope \citep{evalscope} support orchestrating tasks in code and connect external command-line agents through bridges. For state persistence, Inspect AI saves task state and sandbox files so interrupted tasks can resume \citep{inspect-checkpoint}.

\begin{figure}[htbp]
  \centering
  \includegraphics[width=\textwidth]{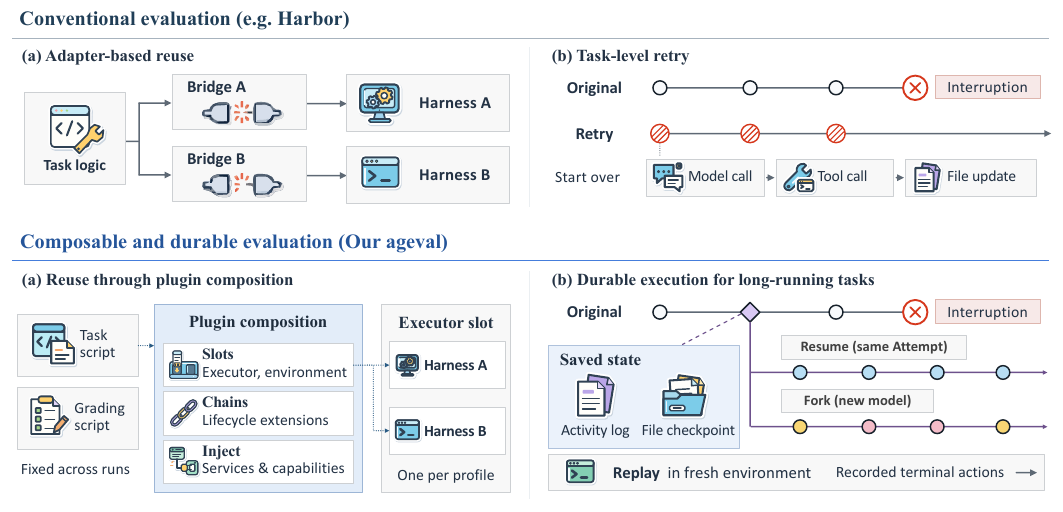}
  \caption{Component reuse and durable execution in long-running agent evaluation. The upper row shows two common practices: writing separate adapters for different harnesses, and rerunning from scratch after an interruption. The lower row shows how ageval switches harnesses through the executor slot while reusing the same task and grading scripts, and pairs activity logs with file snapshots as reusable state. Built on this persisted state, the runtime supports continuing the original single-task run (Attempt), branching with a new model from the same progress, or replaying recorded terminal actions in a clean environment.}
  \label{fig:motivation}
\end{figure}

However, these approaches leave two core limitations. First, coupling interaction control flow to a specific harness keeps cross-configuration adaptation costly. Multi-turn interactions, conditional branches, and multi-role collaborations are often scattered across benchmark wrappers, harness-specific execution components, or external agent bridges. Once a task script depends on a specific harness's tool or message interface, switching harnesses requires rewriting the invocation logic. Second, lacking synchronized persistence of conversation and environment state makes long-running execution state difficult to retain and reuse. Workflows that keep only task-level outcomes must restart from scratch after an interruption, unable to jointly restore interaction history and workspace file state or to branch and replay from intermediate progress.

To address these two limitations, we propose \emph{\textbf{ageval}}, a composable and durable framework for evaluating long-running agents that lowers cross-configuration adaptation costs and persists execution state. \textbf{First, programmable task scripts.} To decouple control flow from specific harnesses, task authors write interaction and grading logic via the Python SDK and invoke agents by abstract role, independent of any specific model, harness, or execution environment. \textbf{Second, declarative plugin composition.} To ensure reliable component replacement, researchers select compatible models, harnesses, and environments in configuration, and the framework statically validates component contracts and locks configurations before execution so controlled comparisons reuse the same task script. \textbf{Third, paired activity-log and snapshot persistence.} Because conversation and environment states are rarely saved together, the runtime pairs activity logs with workspace file snapshots, writing each snapshot before appending its log record to maintain recovery points. Built on this infrastructure, the framework supports upper-layer interruption recovery, same-progress model branching, and terminal-action replay. Figure~\ref{fig:motivation} contrasts these two paradigms.

Our main contributions are as follows.
\begin{itemize}
  \item We propose \emph{ageval}, a composable and durable evaluation framework for long-running agents that separates task logic from execution configuration via programmable task scripts and provides a synchronized persistence infrastructure pairing activity logs with file snapshots.
  \item We design a declarative plugin composition and configuration-locking mechanism that statically verifies component interfaces, environment capabilities, and model-parameter contracts before execution, enabling direct reuse of task and grading scripts across compatible configurations. At runtime, we further maintain recovery points by writing workspace file snapshots before appending activity-log records, offering a unified foundation for upper-layer interruption recovery, same-progress branching, and action replay.
  \item We open-source the \emph{ageval} runtime and evaluation Hub, and report empirical results for seven frontier models across five benchmark categories. The results show that relative model rankings diverge by task type, and archived trajectories expose distinct dominant failure modes across models. On self-built long-horizon tasks with injected faults, controlled comparisons centered on interruption recovery further quantify the impact of this persistence mechanism on completion rate, wall-clock time, and token usage.
\end{itemize}

%% file: sections/related.tex
\section{Related Work}
\label{sec:related}
\subsection{Agent Benchmarks}
Agent benchmarks across domains adopt distinct interaction patterns and grading protocols. For example, SWE-bench evaluates defect resolution in code repositories \citep{swebench}, $\tau$-bench focuses on multi-turn tool dialogue and its resulting environment state \citep{taubench}, Terminal-Bench determines outcomes via verification programs in executable terminals \citep{terminalbench}, and MultiAgentBench targets multi-agent collaboration and competition \citep{multiagentbench}. However, existing benchmarks often presuppose specific task interfaces and environment conventions, requiring repeated adaptation when migrated to other execution backends \citep{harbor-adapters}. To address this coupling, ageval decouples task logic from underlying backends by invoking environment plugins and per-role executors through unified interfaces. This enables researchers to swap compatible harnesses and environments through configuration alone under fixed tasks and grading criteria, avoiding repeated task adaptation for each backend.

\subsection{Agent Evaluation Frameworks}
\label{sec:eval-frameworks}
Core design choices in agent evaluation frameworks span both decoupling tasks from runtime components and preserving execution progress for interruption recovery (Table~\ref{tab:capabilities}). \textbf{For component decoupling}, Harbor packages instructions, environments, and verifiers into standard task directories with custom Python agent extensions \citep{harbor}, and its adapter project validates semantic preservation through parity experiments \citep{harbor-adapters}. AgentCompass separates Benchmark, Harness, Environment, and model configurations, providing preflight compatibility checks and benchmark-managed interaction loops \citep{agentcompass}. \textbf{For interaction orchestration}, Inspect AI provides stateful solvers, multi-agent collaboration interfaces, and external agent bridges \citep{inspect}, while EvalScope provides customizable native tool-calling loops and external CLI bridges \citep{evalscope}. \textbf{For execution history}, action replay re-executes recorded operations, whereas checkpoint recovery continues from saved state. SWE-agent replays recorded actions in an environment for debugging and demonstration construction \citep{sweagent}. Inspect AI checkpoints agent state, sandbox files, and events to resume unfinished tasks on retry \citep{inspect-checkpoint}. Pi Durable records step intent and distinguishes tools safe to retry from non-repeatable calls \citep{pi-durable}.

However, existing frameworks still lack unified preflight contract checks when replacing heterogeneous harnesses, and most workflows retain only task-level outcomes without jointly persisting interaction history and workspace state. To this end, ageval statically validates plugin interfaces, environment capabilities, and model-parameter contracts at configuration locking, and writes workspace file snapshots before appending activity-log records at runtime. This enables researchers to safely swap compatible components under fixed tasks and grading criteria while supporting interruption recovery, same-progress branching, and action replay from paired recovery points.

\DeclareRobustCommand{\capyes}{\textcolor[RGB]{0,122,77}{\ding{51}}}
\DeclareRobustCommand{\cappart}{\textcolor[RGB]{29,78,216}{\tikz[baseline=-0.52ex]{\fill (0,0) -- (0,0.62ex) arc (90:270:0.62ex) -- cycle; \draw[line width=0.35pt] (0,0) circle (0.62ex);}}}
\DeclareRobustCommand{\capno}{\textcolor[RGB]{200,75,0}{\ding{55}}}
\begin{table}[!t]
  \centering
  \small
  \caption{Comparison of representative agent evaluation frameworks. \capyes{} denotes full native support, \cappart{} denotes partial or conditional support or a need for custom extensions, and \capno{} denotes support absent from the cited public versions and documentation. \textbf{Ours} denotes ageval. See Appendix~\ref{app:capabilities} for the criteria and evidence.}
  \label{tab:capabilities}
  \setlength{\tabcolsep}{3.5pt}
  \begin{tabularx}{\textwidth}{>{\raggedright\arraybackslash}p{0.31\textwidth}*{4}{>{\centering\arraybackslash}X}>{\columncolor{lightgray}\centering\arraybackslash}p{0.09\textwidth}}
    \toprule
    \textbf{Comparison Dimension} & \textbf{Harbor} & \textbf{AgentCompass} & \textbf{Inspect AI} & \textbf{EvalScope} & \textbf{Ours} \\
    & {\scriptsize\citep{harbor}} & {\scriptsize\citep{agentcompass}} & {\scriptsize\citep{inspect}} & {\scriptsize\citep{evalscope}} & {\scriptsize\citep{ageval}} \\
    \midrule
    \textbf{Programmable tasks decoupled from agent \& environment} & \cappart & \cappart & \cappart & \cappart & \capyes \\
    \textbf{In-task concurrent multi-agent execution} & \cappart & \cappart & \capyes & \capno & \capyes \\
    \textbf{Runtime component extensions \& lifecycle plugins} & \capyes & \cappart & \capyes & \cappart & \capyes \\
    \textbf{Preflight compatibility checks \& config locking} & \cappart & \cappart & \capno & \capno & \capyes \\
    \textbf{Durable execution (resume, fork \& replay)} & \capno & \capno & \cappart & \capno & \capyes \\
    \textbf{Evaluation Hub (datasets, leaderboards \& hosting)} & \capyes & \capno & \capno & \capno & \capyes \\
    \bottomrule
  \end{tabularx}
\end{table}

\subsection{Execution Environments}
Agent execution environments span local processes, containers, and remote cloud sandboxes. Frameworks and runtimes such as AgentCompass \citep{agentcompass}, Inspect AI \citep{inspect}, Daytona \citep{daytona}, and OpenSandbox \citep{opensandbox} provide lifecycle management, file access, and command execution interfaces to encapsulate their supported deployment backends.

However, if an executor directly invokes provider-specific SDKs or relies on backend-specific process launchers, agent orchestration remains tightly coupled to the underlying execution environment. Following a unified environment abstraction, ageval defines a standard environment interface covering lifecycle management, command execution, file transfer, and bidirectional stdio communication, with environment plugins encapsulating backend transport details. This enables a single executor to run directly across local, container, and cloud sandboxes that satisfy its capability requirements without rewriting environment access code.

%% file: sections/method.tex
\section{Framework}
\label{sec:framework}
\subsection{Design Overview}
\label{sec:overview}
To resolve cross-configuration adaptation overhead and the lack of synchronized state persistence, ageval decouples task logic, runtime components, and durable execution state. Task scripts inside each evaluation dataset orchestrate agent interactions, while grading scripts evaluate outcomes from execution artifacts (Section~\ref{sec:workflow}). Environment plugins encapsulate backend operations, executors expose a uniform role-invocation interface, and model parameters are configured independently (Section~\ref{sec:components}). The framework composes these components through declarative plugins, statically validating compatibility and locking configurations before launch (Section~\ref{sec:plugins}).

\begin{figure}[htbp]
  \centering
  \includegraphics[width=\textwidth]{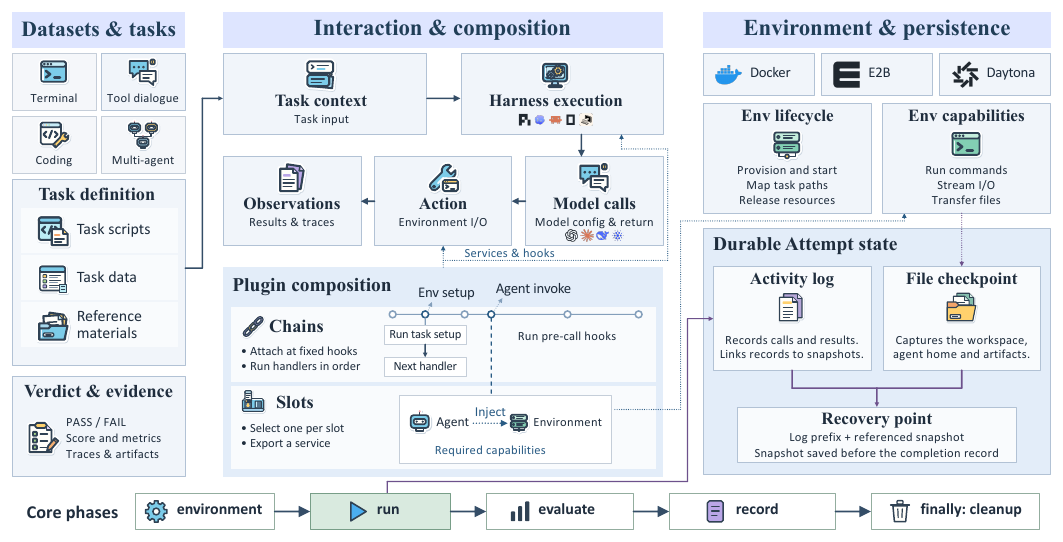}
  \caption{Components and data flow of ageval. The left column shows task definitions and evaluation evidence, the middle column shows harness interaction and plugins, and the right column shows execution environments and durable state. The bottom shows Core's environment preparation, run, grading, and record phases in order, followed by unified resource cleanup on exit. A file snapshot referenced by a completion record and its corresponding activity-log prefix form a recovery point, while reference materials remain visible only during grading.}
  \label{fig:framework}
\end{figure}

During execution, the runtime core (Core) advances each single-task run (Attempt) through four sequential phases: environment preparation, task execution, grading, and evidence recording, followed by unified resource cleanup on exit. Along the run, Core pairs activity logs with workspace file snapshots to jointly capture invocation history and environment state, providing a unified foundation for upper-layer interruption recovery, same-progress model branching, and terminal-action replay (Section~\ref{sec:durability}). Both the local command-line tool (CLI) and the hosted Hub service execute through this shared engine (Section~\ref{sec:hub}). Figure~\ref{fig:framework} illustrates the overall component responsibilities and data flow.

\subsection{Programmable Task Scripts}
\label{sec:workflow}
To avoid coupling task control flow to a specific harness or execution backend, task authors implement interaction and grading logic via the Python SDK as separate task and grading scripts. Core invokes the two scripts sequentially during execution and evaluation, leaving the concrete model, harness, and environment to external configuration.

\textbf{Task scripts.} Task scripts drive multi-turn interactions, conditional branches, and multi-agent collaborations from task inputs and invoke agents by abstract role. For example, $\tau^3$-bench reuses a single multi-turn service-dialogue workflow across tasks in the same dataset. In controlled comparisons, researchers fix the task script and auxiliary roles such as the user simulator, replacing only the model or harness of the evaluated solver role.

\textbf{Grading scripts.} The grading script (evaluator) defines acceptance criteria independently, using either programmatic checks or an independently configured judge role. To prevent leakage during solving, reference materials stay hidden throughout the run phase and enter only at grading. Once task execution finishes, Core immediately seals solver sessions so they can no longer invoke tools or write files, then harvests declared workspace artifacts into snapshots. Grading reuses the run environment by default, and when isolated grading is enabled, Core launches a fresh scoring container and copies both artifact snapshots and reference materials into it before evaluation. Final PASS and FAIL verdicts come solely from the evaluator, while runtime exceptions or invalid states are recorded as ERROR.

\subsection{Component Interfaces and Contracts}
\label{sec:components}
To determine before launch whether components can compose safely, ageval enforces explicit contracts over plugin interfaces, declared operational capabilities, and executor-supported model parameters.

\textbf{Environment.} Environment plugins encapsulate lifecycle management, command execution, file transfer, and path mapping behind a uniform interface and declare the set of capabilities they provide. Through this contract, an executor runs unchanged across local, Docker, SSH, E2B, or Daytona backends that satisfy its capability requirements.

\textbf{Executor.} The executor exposes a unified role-session interface for CLI harnesses, host-side agent loops, in-environment workers, and direct model API calls, while declaring required environment capabilities. Task scripts can invoke Agent Client Protocol (ACP) \citep{acp} or HTTP backends through the same interface. Tool-loop differences between the two backends are detailed in Appendix~\ref{app:model}.

\textbf{ModelSpec.} Core parses the model settings inside each role's run configuration (profile) into a standalone ModelSpec consumed by the selected executor. Each executor explicitly declares supported model protocols and parameter fields, and the runtime strictly follows the locked protocol. Field constraints are detailed in Appendix~\ref{app:model}.

\subsection{Plugin Composition and Configuration Locking}
\label{sec:plugins}
\subsubsection{Slots and Dependency Injection}
To keep task logic intact when swapping runtime components, ageval composes plugins through \emph{exclusive slots}, \emph{chain slots}, and dependency injection. Exclusive slots select one implementation each for the environment and per-role executors and export them as services. Executors declare required environment capabilities via \texttt{inject}, and Core verifies at configuration locking whether the chosen environment satisfies those requirements.

\begin{figure}[htbp]
  \centering
  \includegraphics[width=\textwidth]{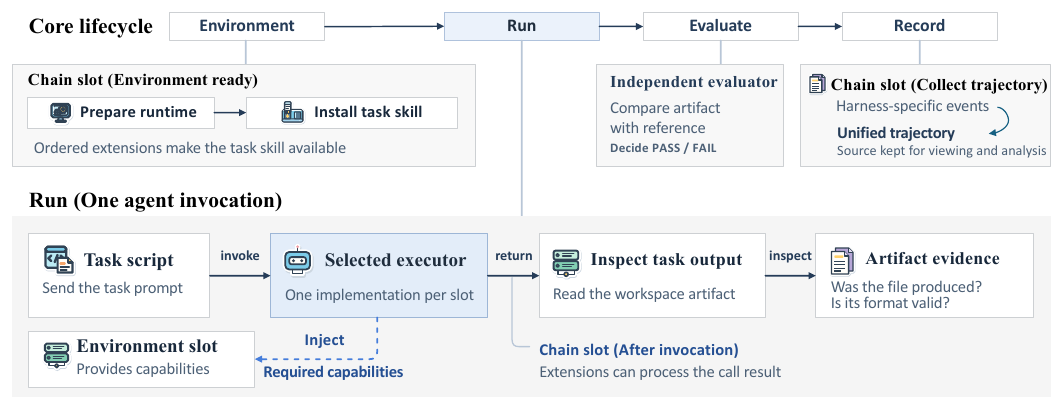}
  \caption{Example of one invocation under the plugin mechanism. The top marks environment preparation, grading, and trajectory normalization in the Core lifecycle, and the bottom expands how the task script issues the call and checks the artifact. The blue dashed line represents the executor's capability dependency on the selected environment. Chain slots invoke extensions in registration order at the corresponding nodes.}
  \label{fig:plugin-composition}
\end{figure}

Chain slots invoke registered extensions in registration order at fixed lifecycle hooks of Core. Figure~\ref{fig:plugin-composition} illustrates this mechanism for a single agent invocation. At the environment-ready hook, extensions prepare the runtime and install task skills in order. At the call-return hook, extensions process the agent's response before the task script verifies workspace artifact existence and format to decide the next step. At the record hook, extensions normalize native events from heterogeneous harnesses into a unified trajectory schema while retaining event provenance for inspection in a shared Viewer.

\subsubsection{Registration and Configuration Locking}
To catch incompatible component combinations before provisioning an environment, Core statically validates plugin bindings against task definitions, run configurations, and plugin declarations. Once all checks pass, Core locks the configuration and generates a digest verified during recovery.

Let $T$, $P$, and $\mathcal{R}$ denote the task definition, merged run configuration, and plugin registry. Resolution $G = \operatorname{Resolve}(T,P,\mathcal{R})$ records slot bindings, extension order, and service providers for each profile.

For any profile $r$, let $B_r$ map service names in $G$ to their selected implementations. If plugin $p$ declares an \texttt{inject} dependency on service $s$, let $\operatorname{Req}(p,s)$ be its requested capability set and $\operatorname{Cap}(B_r(s))$ be the capabilities declared by the chosen implementation. The dependency is valid if and only if $s$ is exported and its capabilities cover the request, namely
\[
  s \in \operatorname{dom}(B_r) \qquad \text{and} \qquad \operatorname{Req}(p,s) \subseteq \operatorname{Cap}(B_r(s)).
\]
Passing all checks yields the locked configuration $\Lambda = \operatorname{Freeze}(T,P,G)$. The full locking procedure appears in Algorithm~\ref{alg:lock}.

\subsection{Durable Execution for Long-Running Tasks}
\label{sec:durability}
To jointly preserve conversation context and environment state, Core maintains an underlying persistence infrastructure pairing an activity log with workspace file snapshots during each Attempt. The activity log records role invocations, tool interactions, and their outcomes in order, while workspace file snapshots capture the corresponding environment file state.

Let $A$ denote a source Attempt with locked configuration $\Lambda_A$. When the $k$th activity log record $\ell_k$ is a completion record referencing a retained file snapshot $C_k$, the log prefix $L_{\le k}$ through that record and the snapshot together define a recovery point
\[
  D_k = (L_{\le k}, C_k).
\]
To prevent crashes from leaving dangling references, Core strictly persists the file snapshot before appending the completion record that references it. Let $A'$ denote a derived Attempt with locked configuration $\Lambda_{A'}$, and let $U_A$ denote the sequence of replayable terminal commands or Model Context Protocol (MCP) tool calls extracted from the activity log of $A$. Built on this paired persistence infrastructure and locked configuration boundary, the runtime exposes three upper-layer operations summarized in Table~\ref{tab:durable-operations}.

\textbf{Interruption recovery.} Core reconnects to the original environment when possible or rebuilds it from $D_k$. Upon re-entering the task script, Core replays matching completed calls from the log and the executor restores its session. Automatic suite recovery requires a matching lock digest (Algorithm~\ref{alg:resume}). Explicit \texttt{--resume} also accepts a new validated configuration and records its differences from $\Lambda_A$.

\textbf{Branching and action replay.} Forking creates a new Attempt $A'$ from a forkable recovery point $D_k$, inheriting execution history and file state in an isolated environment and advancing under a new locked configuration $\Lambda_{A'}$ to compare models from identical execution progress. Replay starts $A'$ from a clean initial environment, executes the commands or tool calls in $U_A$ in order, and optionally grades the newly produced artifacts.

\begin{table}[htbp]
  \centering
  \small
  \caption{Three upper-layer operations built on paired activity logs and file snapshots.}
  \label{tab:durable-operations}
  \begin{tabularx}{\linewidth}{@{}lXX@{}}
    \toprule
    Operation & Starting point & Attempt and execution \\
    \midrule
    \texttt{resume} & Original environment if reusable, or $D_k$ & Continue $A$ in place and record any lock changes. \\
    \texttt{fork} & Forkable $D_k$ & Start $A'$ under $\Lambda_{A'}$. \\
    \texttt{replay} & Initial environment & Start $A'$, replay $U_A$, and optionally grade the new artifacts. \\
    \bottomrule
  \end{tabularx}
\end{table}

\subsection{Hub and Evaluation Services}
\label{sec:hub}
To make evaluation configurations, hosted runs, and run evidence easy to share and audit, ageval provides an open-source Hub web platform alongside the local CLI. Researchers can publish agent packages, submit hosted evaluation jobs, and inspect run records on the Hub (\href{https://ageval.zjureal.com/leaderboard}{ageval.zjureal.com/leaderboard}).

\textbf{Hosted evaluation.} A background worker receives dataset evaluation jobs from the Hub, executes them in cloud sandboxes, and returns outcomes and evidence. The worker invokes the same entry point as the local CLI, preserving identical configuration locking, execution, and grading semantics.

\textbf{Result inspection.} Every leaderboard score links directly to its underlying Attempt evidence. Researchers can inspect locked configurations, grading details, interaction trajectories, and workspace artifacts per task to diagnose anomalies and compare agents. Public evaluation records for this paper are hosted on the Hub, and adapted benchmarks and harnesses are listed in Appendix~\ref{app:inventory}.

%% file: sections/experiments.tex
\section{Experiments}
\label{sec:experiments}
\subsection{Experimental Settings}
\label{sec:exp-setup}
Guided by the two goals raised in the introduction, our experiments comprise two controlled comparisons. The capability comparison tests whether ageval supports large-scale cross-model and cross-harness evaluation while characterizing capability profiles, resource efficiency, and failure modes. The interruption-recovery comparison injects faults into self-built long-horizon tasks, using interruption recovery to evaluate how the paired activity-log and file-snapshot persistence mechanism affects task completion and rerun overhead.

\textbf{Capability comparison.} The evaluation covers seven model configurations (Table~\ref{tab:main}) across five benchmark categories spanning software engineering, tool dialogue, terminal operation, knowledge QA, and office automation. Deep-SWE \citep{deepswe} runs \texttt{miniswe} in Docker, $\tau^3$-bench fixes its user simulator to \texttt{deepseek-v4.1-flash}, and Terminal-Bench 2 (TB2) \citep{terminalbench} connects \texttt{pi} and \texttt{opencode} via ACP to examine harness-swapping effects. Knowledge QA uses Humanity's Last Exam (HLE) \citep{hle,hle-verified} graded uniformly by \texttt{qwen3.7-max}, and office automation uses AutomationBench \citep{automationbench}. All configurations report one final settled outcome per task. Task counts, model settings, and metric definitions appear in Appendix~\ref{app:exp-config}.

\textbf{Interruption-recovery comparison.} Crossing three difficulty tiers with three topics produces nine long-horizon instances evaluated with \texttt{deepseek-v4.1-flash} at \texttt{high} reasoning effort. We define one campaign as the full execution sequence of an instance under a given condition and seed until passing grading or exhausting the rerun cap. Fault injection has two groups: in the fixed-probability group, a controlled proxy returns HTTP 503 per request with probability $p$ \citep{reliabilitybench}. In the fixed-depth group, a single interruption fires when a task first reaches target progress \citep{session-crash-recovery}, where depth $d$ is the fraction of revealed acceptance cases over the instance total. We compare three variants: A continues the original Attempt via \texttt{ageval --resume}, B reruns from scratch as a new ageval Attempt, and C reruns from scratch as a new Harbor trial. Fault conditions and sample sizes appear in Section~\ref{sec:ops-evidence}, with filtering and statistical rules in Appendix~\ref{app:recovery}.

\subsection{Main Results}
\begin{table}[htbp]
  \centering
  \footnotesize
  \caption{The upper region reports pass rates (\%) on five task categories, and --- denotes an unscheduled evaluation. The first three rows of the lower region report task completion rates, with 45 campaigns per variant under each condition (covering 9 instances and 5 seeds). The last two rows report resource savings of \texttt{ageval --resume} over \texttt{ageval} from scratch for tokens and wall-clock time respectively. Bold marks the highest pass rate per upper column, the highest completion rate under no-fault and fixed-probability conditions, and savings at $p = 6\%$ and $d = 80\%$. Statistical definitions appear in Appendix~\ref{app:recovery}.}
  \label{tab:main}
  \setlength{\tabcolsep}{2.5pt}
  \renewcommand{\arraystretch}{1.16}
  \setlength{\heavyrulewidth}{0.7pt}
  \setlength{\lightrulewidth}{0.45pt}
  \definecolor{recoverydivider}{HTML}{B0B7C0}
  \definecolor{subrulegray}{HTML}{9AA2AC}
  \newcommand{\depthboundary}[2]{\multicolumn{1}{!{#1}c}{#2}}
  \begin{tabular*}{\textwidth}{@{\hspace{3pt}}l@{\extracolsep{\fill}}cccccccc@{\hspace{3pt}}}
    \toprule
    \rowcolor{regioncap}\multicolumn{9}{@{}l@{}}{\rule{0pt}{2.3ex}\rule[-0.7ex]{0pt}{0pt}\hspace{3pt}\textbf{Capability comparison: cross-model pass rates on five benchmark categories}} \\
    \addlinespace[2pt]
    \multirow{3}[5]{*}{\textbf{Model}} & \textbf{Software Eng.} & \multicolumn{3}{c}{\textbf{Tool Use}} & \multicolumn{2}{c}{\textbf{Terminal}} & \textbf{Knowledge} & \textbf{Productivity} \\
    \cmidrule[0.55pt](l{0.35em}r{0.35em}){2-2}\cmidrule[0.55pt](l{0.35em}r{0.35em}){3-5}\cmidrule[0.55pt](l{0.35em}r{0.35em}){6-7}\cmidrule[0.55pt](l{0.35em}r{0.35em}){8-8}\cmidrule[0.55pt](l{0.35em}r{0.25em}){9-9}
    & Deep-SWE & \multicolumn{3}{c}{$\tau^3$-bench} & \multicolumn{2}{c}{Terminal-Bench 2} & HLE & AutomationBench \\
    \arrayrulecolor{subrulegray}\cmidrule[0.3pt](l{0.35em}r{0.35em}){2-2}\cmidrule[0.3pt](l{0.35em}r{0.35em}){3-5}\cmidrule[0.3pt](l{0.35em}r{0.35em}){6-7}\cmidrule[0.3pt](l{0.35em}r{0.35em}){8-8}\cmidrule[0.3pt](l{0.35em}r{0.25em}){9-9}\arrayrulecolor{black}
    & miniswe & airline & retail & telecom & pi & opencode & openai-http & openai-http \\
    \midrule
    claude-opus-5-5 & \textbf{76.1} & --- & --- & --- & \textbf{71.9} & --- & 64.7 & 45.0 \\
    gpt-6.1-sol & 52.2 & --- & --- & --- & 68.5 & --- & 78.5 & 48.3 \\
    qwen4-max & 67.3 & \textbf{90.0} & \textbf{90.4} & \textbf{99.1} & 50.6 & 44.9 & \textbf{79.2} & \textbf{62.5} \\
    qwen3.8-max & 61.1 & \textbf{90.0} & 84.2 & 86.0 & 38.2 & 37.1 & 70.5 & 49.3 \\
    deepseek-v4-pro & 32.7 & 88.0 & 82.5 & 95.6 & 25.8 & 30.3 & 69.1 & 17.7 \\
    deepseek-v4.1-flash-1017 & 69.9 & 86.0 & 86.0 & 92.1 & 69.7 & \textbf{65.2} & 62.1 & 44.5 \\
    glm-5.3 & 57.5 & 84.0 & \textbf{90.4} & 93.9 & 24.7 & 36.0 & 55.0 & 46.5 \\
    \midrule
    \rowcolor{regionrec}\multicolumn{9}{@{}l@{}}{\rule{0pt}{2.3ex}\rule[-0.7ex]{0pt}{0pt}\hspace{3pt}\textbf{Interruption-recovery comparison: self-built long-horizon tasks with injected faults}} \\
    \addlinespace[1.5pt]
    \textbf{Variant} & No-fault & $p=2\%$ & $p=3\%$ & $p=6\%$ & $p=10\%$ &
      \depthboundary{\raisebox{\ht\strutbox}[0pt][0pt]{%
        \tikz[remember picture,overlay,baseline]\coordinate (recovery-depth-top) at (-0.45em,0);%
      }}{$d=20\%$} & $d=50\%$ & $d=80\%$ \\
    \midrule
    \texttt{ageval --resume} & \textbf{100.0\%} & \textbf{97.8\%} & \textbf{100.0\%} & \textbf{95.6\%} & \textbf{75.6\%} & 100.0\% & 100.0\% & 100.0\% \\
    \texttt{ageval} from scratch & \textbf{100.0\%} & \textbf{97.8\%} & 97.8\% & 60.0\% & 33.3\% & 100.0\% & 100.0\% & 100.0\% \\
    \texttt{Harbor} from scratch & 97.8\% & \textbf{97.8\%} & 97.8\% & 66.7\% & 37.8\% & 100.0\% & 100.0\% & 100.0\% \\
    \midrule
    Token saved & --- & 25.3\% & 35.8\% & \textbf{40.0\%} & 19.4\% & 14.6\% & 27.0\% & \textbf{42.8\%} \\
    Wall saved & --- & 21.7\% & 34.4\% & \textbf{42.8\%} & 38.7\% &
      \depthboundary{\raisebox{-\dimexpr\dp\strutbox+\aboverulesep\relax}[0pt][0pt]{%
        \tikz[remember picture,overlay,baseline]
          \draw[recoverydivider,line width=0.4pt] (recovery-depth-top) -- (-0.45em,0);%
      }}{12.4\%} & 27.4\% & \textbf{32.0\%} \\
    \bottomrule
  \end{tabular*}
\end{table}

\textbf{No single model dominates every dimension, and model strengths diverge clearly by task type.} The upper region of Table~\ref{tab:main} summarizes pass rates for seven models across five task categories (eight evaluation columns), with five models leading at least one column. Specifically, \texttt{claude-opus-5-5} leads software engineering and \texttt{pi}-driven terminal tasks (76.1\% on Deep-SWE, 71.9\% on TB2 \texttt{pi}). \texttt{qwen4-max} leads knowledge QA, office automation, and tool dialogue (79.2\% on HLE, 62.5\% on AutomationBench, 93.9\% aggregate on $\tau^3$-bench), tying for first on \texttt{airline} (90.0\%) with \texttt{qwen3.8-max} and on \texttt{retail} (90.4\%) with \texttt{glm-5.3}. On TB2 \texttt{opencode}, \texttt{deepseek-v4.1-flash} ranks first at 65.2\%.

\textbf{Rank reversals occur not only across families but also for individual models and same-family variants.} Within the DeepSeek family, \texttt{deepseek-v4-pro} scores 95.6\% on \texttt{telecom} compared with 92.1\% for \texttt{deepseek-v4.1-flash}, yet on AutomationBench the two reverse to 17.7\% and 44.5\%. Similarly, \texttt{claude-opus-5-5} ranks first on Deep-SWE and TB2 \texttt{pi} but fifth on both HLE and AutomationBench.

\textbf{Interruption recovery improves completion at high fault rates, while its time and economic benefits vary across fault regimes.} The lower region of Table~\ref{tab:main} summarizes completion rates and resource savings across all conditions. Up to $p=3\%$, all three variants nearly finish, whereas sharp separation emerges at $p=6\%$: as acceptance cases grow from 10 to 30, completion plunges from 87\% to 27\% for B and from 87\% to 40\% for C, while A slips only from 100\% to 93\% (Figure~\ref{fig:recovery}(a)). At the highest fault rate ($p=10\%$), pooled completion is 75.6\% for A versus 33.3\% for B and 37.8\% for C. Token savings peak at 40.0\% at $p=6\%$ and recede to 19.4\% at $p=10\%$ (Figure~\ref{fig:recovery}(b)). Under fixed depths, later crashes eliminate more repeated work, raising token savings from 14.6\% to 42.8\%. Below, we analyze harness effects, resource trade-offs, failure trajectories, and recovery gains.

\subsection{Analysis}
\subsubsection{RQ1. How much does switching the harness change evaluation outcomes?}
\textbf{Switching harnesses under fixed models and reasoning effort yielded no statistically significant difference in overall pass rate (Table~\ref{tab:harness-pairs}), but tool-call counts and execution wall times diverged substantially.} Across the five matched-effort pairs, \texttt{opencode} cut mean tool calls per task by 8\%--48\% relative to \texttt{pi} (e.g., from 23.1 to 12.0 for \texttt{qwen3.8-max} and from 20.0 to 12.2 for \texttt{glm-5.3}). However, except for \texttt{deepseek-v4.1-flash} (slightly faster under \texttt{opencode}, 282\,s vs.\ 361\,s), median run-phase wall time expanded to 2.1--4.0$\times$ that of \texttt{pi} in the other four pairs, rising from 453\,s to 1,793\,s for \texttt{deepseek-v4-pro} and from 392\,s to 1,364\,s for \texttt{glm-5.3}. Wall time is taken as the per-task median over each Attempt's run phase, with all five pairs detailed in Table~\ref{tab:tb2-tools-time}.

Differences in tool interfaces and default prompts offer a plausible explanation for both phenomena. \texttt{pi} (0.83.0, via \texttt{pi-acp} 0.0.33) emphasizes tool usage and concise responses in its default prompt and exposes general-purpose tools such as \texttt{bash}, making file lookup rely on sequential commands \citep{pi-harness-083}. By contrast, \texttt{opencode} (1.18.12) prompts for code search, implementation, and test verification while providing \texttt{glob} and \texttt{grep} for batch search, reducing call counts on multi-file tasks. Yet more elaborate search and verification steps can lengthen model inference and wait time outside tool execution \citep{opencode-harness-11812}. On the 34 tasks where \texttt{deepseek-v4-pro} finished normally under both harnesses, the median per-task wall-time increase under \texttt{opencode} reached 1,023\,s. This slowdown drove higher timeout failure rates: across the four slower \texttt{opencode} pairs, 46\%--73\% of failures hit the time limit, comprising 26/57 for \texttt{glm-5.3}, 40/62 for \texttt{deepseek-v4-pro}, 35/49 for \texttt{qwen4-max}, and 41/56 for \texttt{qwen3.8-max}.

\subsubsection{RQ2. Do pass rate and resource cost move together?}
\begin{figure}[t]
  \centering
  \includegraphics[width=\textwidth]{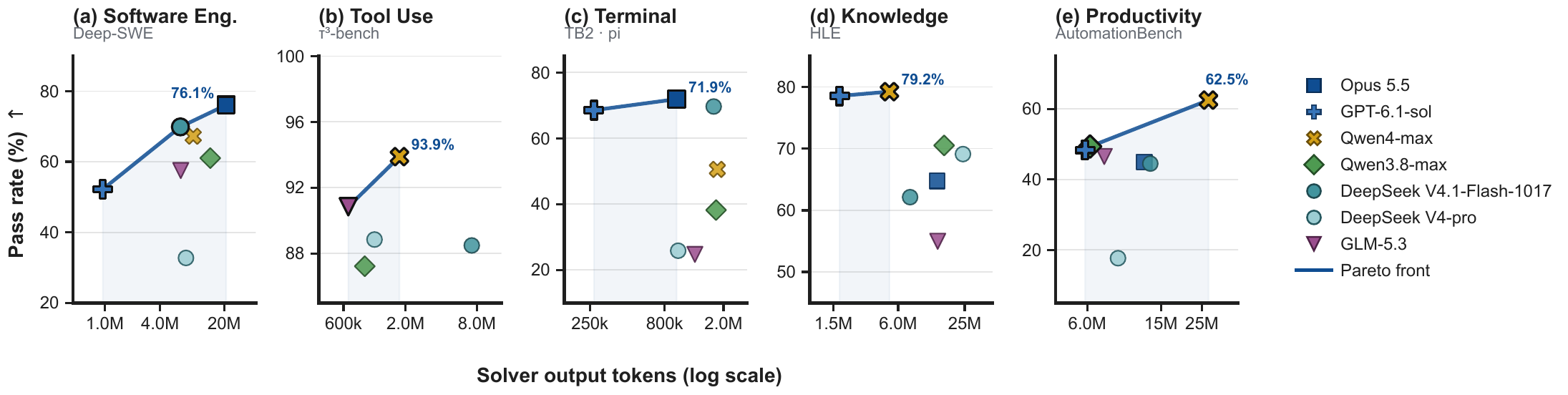}
  \caption{Total solver output tokens (millions, log-scale x-axis) versus pass rate across software engineering, tool use, terminal tasks, knowledge QA, and office automation, with solid lines connecting Pareto fronts. Output tokens count only solver-side generation and exclude input and cached tokens. Totals aggregate one effective settled record per task, omitting tasks lacking usage records from the x-axis. Knowledge QA uses pass rates under a shared judge, and the tool-use panel excludes \texttt{claude-opus-5-5} and \texttt{gpt-6.1-sol}.}
  \label{fig:pareto-cost}
\end{figure}

\textbf{Higher solver output-token consumption does not necessarily yield higher pass rates, and the return on extra tokens varies by task type.} Figure~\ref{fig:pareto-cost} plots total solver output tokens (M denotes millions) against pass rate across the five capabilities in the main table, with solid lines marking Pareto fronts. Along the frontier, software engineering and $\tau^3$-bench exhibit a low-cost-to-high-pass gradient, whereas knowledge QA exhibits clear diminishing returns. Outside the frontier, high-consumption configurations can still underperform: on terminal tasks, \texttt{qwen4-max} spends about 1.8M output tokens yet achieves only 50.6\%, falling well below the frontier.

\textbf{Each task's Pareto frontier is formed by a different set of models, with both low-cost and high-pass leaders shifting across tasks.} On software engineering, the frontier runs through \texttt{gpt-6.1-sol} (about 0.95M, 52.2\%), \texttt{deepseek-v4.1-flash} (about 6.7M, 69.9\%), and \texttt{claude-opus-5-5} (about 21M, 76.1\%). On tool use ($\tau^3$-bench), pass rates cluster tightly across models, with the aggregate frontier spanning \texttt{glm-5.3} (about 0.66M, 90.8\%) to \texttt{qwen4-max} (about 1.78M, 93.9\%). On terminal tasks, the frontier consists of \texttt{gpt-6.1-sol} (about 0.27M, 68.5\%) and \texttt{claude-opus-5-5} (about 0.96M, 71.9\%). On HLE, \texttt{qwen4-max} uses nearly 3$\times$ the output tokens of \texttt{gpt-6.1-sol} (about 4.98M vs.\ 1.71M) for a gain of only 0.7 percentage points (79.2\% vs.\ 78.5\%). On office automation, the frontier passes through \texttt{gpt-6.1-sol} (about 5.84M, 48.3\%) and \texttt{qwen3.8-max} (about 6.21M, 49.3\%) to \texttt{qwen4-max} at the high-cost, high-pass end (about 27.1M, 62.5\%). Cost Pareto plots based on official API list prices appear in Appendix~\ref{app:pareto-usd}.

\subsubsection{RQ3. What do failure trajectories reveal?}
\label{sec:rq3}
\begin{figure}[t]
  \centering
  \includegraphics[width=\textwidth]{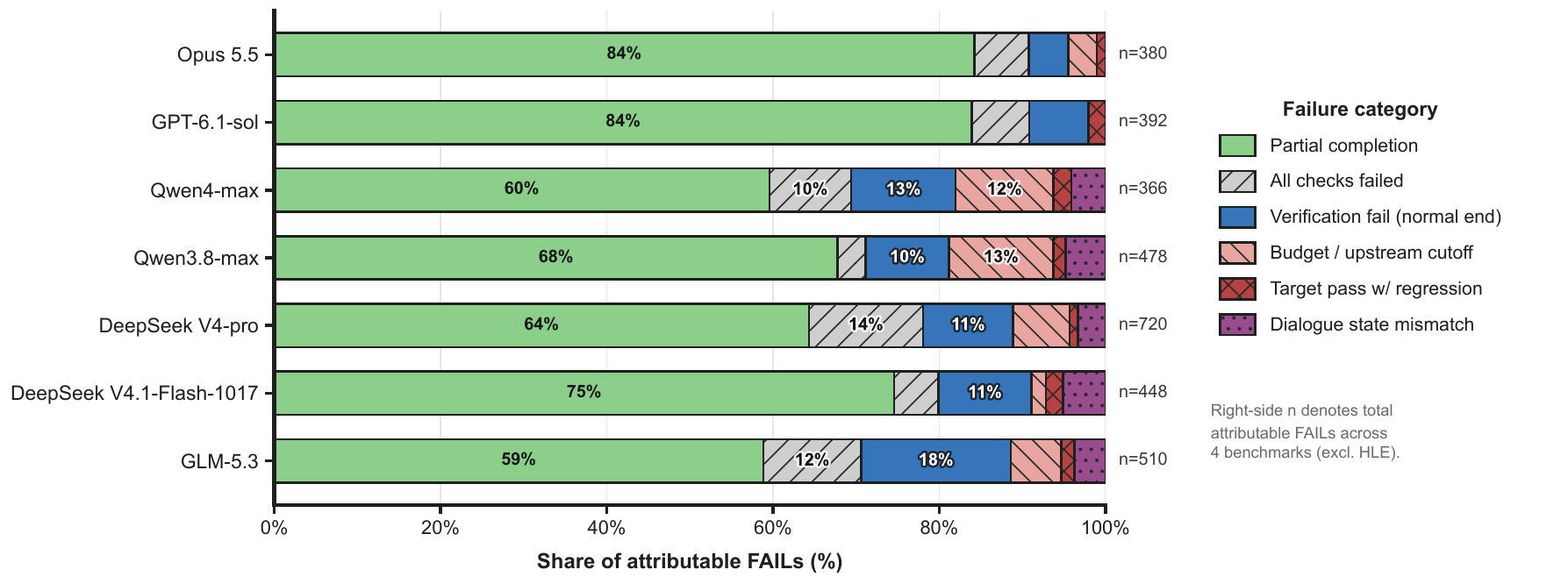}
  \caption{Composition of attributable failures for seven models. Each stacked bar is normalized by the model's total attributable \texttt{FAIL}s across Deep-SWE, Terminal-Bench 2, AutomationBench, and $\tau^3$-bench, and $n$ on the right gives that total. HLE uses a grading model to judge final answers, and its pass rate is reported separately.}
  \label{fig:fail-attribution}
\end{figure}

\textbf{Archived trajectories separate outwardly identical failures into distinct mechanisms such as partial completion, regressions, and budget exhaustion.} Binary pass rates alone cannot explain why a model fails, so Figure~\ref{fig:fail-attribution} groups attributable \texttt{FAIL}s for seven models across four benchmarks into six categories. On Deep-SWE, 53\%--78\% of failures in each of the six offline-rerun models are partial passes on target tests, and the online-baseline portion of \texttt{claude-opus-5-5} is likewise dominated by this category. Each of those six offline-rerun models also has 7--9 tasks that pass every target test yet regress previously passing tests. On TB2, budget and timeout bottlenecks are prominent, with \texttt{qwen3.8-max}, \texttt{deepseek-v4-pro}, and \texttt{qwen4-max} logging 59, 48, and 43 tasks attributed to budget exhaustion or upstream truncation. On AutomationBench, 39/52 zero-score failures of \texttt{glm-5.3} exhausted the step limit. These diverging compositions show that preserving full trajectories and subscores is essential for diagnosing model weaknesses and harness bottlenecks. Termination events and the Deep-SWE breakdown appear in Tables~\ref{tab:failure-evidence} and~\ref{tab:fail-attribution-swe}.

\subsubsection{RQ4. How much time and cost does interruption recovery save?}
\label{sec:ops-evidence}
The fixed request fault-probability group takes $p \in \{0, 2\%, 3\%, 6\%, 10\%\}$, and the fixed-depth group takes $d \in \{20\%, 50\%, 80\%\}$. Across all 8 conditions, each of the 3 variants repeats 9 instances with 5 seeds (45 campaigns per variant per condition), totaling 1,080 campaigns.

\begin{figure}[t]
  \centering
  \includegraphics[width=\textwidth]{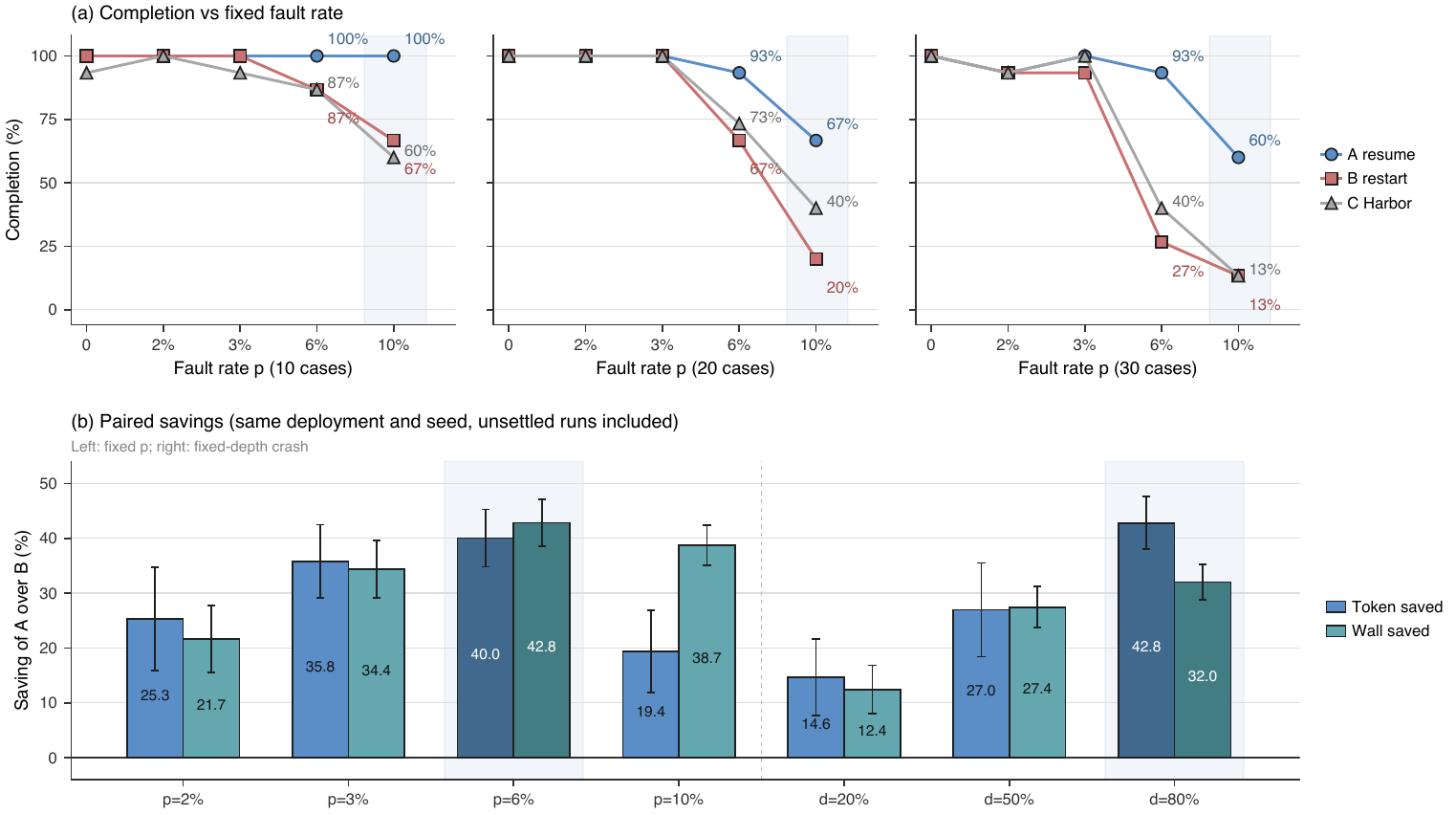}
  \caption{Effects of interruption recovery on task completion and resource consumption. (a) Three tiers with 10, 20, and 30 acceptance cases. Each curve corresponds to one variant, and each point covers 3 instances and 5 seeds. Completion rate counts campaigns passing grading, with the denominator including runs that exhaust the rerun cap without settling. (b) Token and wall-clock savings of variant A over variant B. The left shows the four non-zero fault probabilities and the right shows the three fixed depths, with 45 pairs per condition. Savings are computed from total tokens and total wall-clock time respectively, counting actual consumption of unsettled runs. Error bars are bootstrap standard errors from resampling A--B pairs. Variant definitions and statistical details appear in Appendix~\ref{app:recovery}.}
  \label{fig:recovery}
\end{figure}

\textbf{Under random request faults, interruption recovery substantially improves high-fault completion while cutting repeated execution cost.} At the highest fault rate ($p=10\%$), variant A still completes 60\% of campaigns in the hardest 30-case tier, whereas B and C both drop to 13\% (Figure~\ref{fig:recovery}(a)). Pooled across tiers, token and wall-clock savings at $p=10\%$ are 19.4\% and 38.7\%, below the 40.0\% and 42.8\% peak at $p=6\%$ (Figure~\ref{fig:recovery}(b)). This pullback occurs because from-scratch reruns frequently abort on their first fault at high fault rates, lowering overall completion and shrinking the baseline consumption denominator, which narrows relative savings. By contrast, under the no-fault control both A and B complete every task with a token saving of $-2.3\%$ (95\% interval crossing 0), indicating no detectable overhead from checkpointing itself.

\textbf{Under fixed crash depths, recovery savings grow monotonically as crashes occur later.} Because this group injects a single fault when revealed acceptance cases first reach depth $d$, subsequent reruns encounter no fault and each campaign runs at most twice. All three variants therefore reach 100\% completion, isolating crash timing from incomplete-run baseline distortion. As $d$ increases from 20\% to 50\% and 80\%, token savings of A over B climb steadily from 14.6\% to 27.0\% and 42.8\%, while wall-clock savings rise from 12.4\% to 27.4\% and 32.0\% (Figure~\ref{fig:recovery}(b)). Across every fault-injected condition, the 95\% bootstrap interval for token savings lies strictly above 0 (Table~\ref{tab:recovery-dispersion}). Because Harbor (variant C) also rebuilds containers and reinstalls dependencies on each trial, net recovery benefits are evaluated via the same-framework A-versus-B comparison, with full configurations and cross-framework baseline details in Appendix~\ref{app:recovery}.

%% file: sections/limitations.tex
\section{Limitations}
First, at the system level, although static contract validation and paired activity logs with file snapshots achieve component decoupling and execution-state persistence, configuration locking still relies on explicit plugin capability declarations. Reusing task scripts across harnesses also requires compatible tool and message semantics. On top of the persistence infrastructure, \texttt{fork} is currently restricted to single-session branching under a fixed harness, \texttt{replay} supports \texttt{miniswe} terminal commands and MCP tool calls that pass preflight checks, and validation of within-task concurrent sessions centers on HTTP scenarios. Second, at the experimental level, although we conduct controlled comparisons across seven frontier models, five benchmark categories, and fault-injected tasks, capability runs report one settled outcome per task and configuration over a bounded set of models, benchmarks, and harnesses. Accordingly, the Pareto fronts reflect only the tested configurations, cost estimates rely on public API list prices with a few tasks lacking parseable usage, and trajectory attribution applies only to Attempts with complete retained records. Controlled fault-injection validation of the persistence mechanism currently focuses on \texttt{resume} over self-built long-horizon tasks with 10, 20, and 30 acceptance cases, and generalizing these gains to more complex production failure distributions remains for future study.

%% file: sections/conclusion.tex
\section{Conclusion}
We present and open-source \emph{ageval}, a composable and durable framework for evaluating long-running agents that addresses cross-configuration adaptation and execution-state persistence. Through programmable task scripts, declarative plugin composition, and preflight configuration locking, \emph{ageval} decouples task logic from execution backends. At runtime, it writes workspace file snapshots before appending activity-log records to jointly preserve conversation and environment state. Combined with phase isolation, this infrastructure ensures grading independence and traceable evidence, providing a unified foundation for upper-layer interruption recovery, same-progress branching, and action replay. Empirical results across seven frontier models and five benchmark categories show that outcomes depend jointly on task type, harness choice, and execution environment, and that aggregate pass rates alone obscure both resource efficiency and underlying failure mechanisms. Archived trajectories further expose diverging dominant failure modes across models, including step or budget exhaustion, verification failures after normal completion, partial target passes, and test regressions. On self-built long-horizon tasks with injected faults, controlled comparisons using interruption recovery confirm the completion and cost gains of this infrastructure: at a 10\% request fault rate, completion reaches 75.6\% versus 33.3\% and 37.8\% for two from-scratch rerun baselines. Under fixed crash depths, paired token usage drops by 14.6\%--42.8\%.

%% file: sections/appendix.tex
\section{Criteria and Evidence for Capability Ratings}
\label{app:capabilities}
This appendix details the evaluation criteria and public documentation supporting the framework comparisons in Section~\ref{sec:eval-frameworks} and Table~\ref{tab:capabilities}.

\textbf{Programmable tasks decoupled from agent and environment.} A task script must orchestrate interactions and preserve the task logic when a compatible agent or environment is replaced. Harbor defaults to instruction files and sequential steps, with complex dynamic logic handled by a custom agent. AgentCompass's \texttt{HarnessFreeBenchmark} manages multi-role interactions internally and requires external harnesses to be disabled. Switching external CLIs in Inspect AI or EvalScope requires adapting the relevant solver, native loop, or bridge \citep{harbor,agentcompass,inspect,evalscope}.

\textbf{In-task concurrent multi-agent execution.} Concurrency is assessed by whether multiple agent sessions can advance in parallel within a single task. Harbor relies on custom agents or specific adapters, and AgentCompass supports concurrent subagents within a specific search harness. Inspect AI provides native parallel workflows \citep{harbor,agentcompass,inspect}. ageval bounds concurrency through its SDK and runtime, with support currently declared by the \texttt{openai-http} and ACP executors. Appendix~\ref{app:model} describes the SDK behavior.

\textbf{Runtime component extensions and lifecycle plugins.} Full support requires extension interfaces for both agents and environments, along with lifecycle plugin registration. Harbor provides custom agents, sandboxes, and job or trial plugins (\href{https://docs.harborframework.com/plugins/custom-plugins}{Harbor plugin documentation}). Inspect AI provides packaged solvers, sandboxes, and hooks (\href{https://inspect.aisi.org.uk/extensions.html}{Inspect AI extension documentation}). ageval provides exclusive slots, chain slots, and dependency injection. AgentCompass's component registration and trajectory analyzers and EvalScope's model and benchmark adapters each cover part of this dimension \citep{agentcompass,evalscope}.

\textbf{Preflight compatibility checks and configuration locking.} Full support requires validating declared environment capabilities and model-parameter contracts before execution, then locking the configuration and generating a digest. Harbor's \texttt{harbor lint} checks task structure and safety rules. AgentCompass provides preflight compatibility checks. The cited public sources for each framework cover part of the required preflight checks, so both are rated as partial support \citep{harbor,agentcompass}.

\textbf{Durable execution (resume, fork and replay).} Full support requires restoring session and file state after a mid-task interruption, branching from a checkpoint with a different model, and replaying recorded terminal actions. Inspect AI provides mid-task recovery for checkpoint-aware scaffolds and is rated as partial support on this combined criterion. Harbor provides queue pauses, post-run trajectory loading, and local CLI session continuation. AgentCompass supports reuse of completed Attempts \citep{inspect-checkpoint,harbor,agentcompass}. In ageval, branching is limited to a single session with a fixed harness, and replay supports \texttt{miniswe} terminal commands and MCP tool calls, with optional semantic comparison of MCP outputs. See Section~\ref{sec:durability} for ageval's runtime behavior.

\textbf{Evaluation Hub (datasets, leaderboards and hosting).} Full support requires a framework-provided Hub for publishing datasets, displaying leaderboards, and hosting runs. The Harbor and ageval Hubs both provide all three. EvalScope can source datasets from ModelScope \citep{evalscope}. This row assesses the evaluation framework's own Hub. See Section~\ref{sec:hub} for ageval's Hub and the \href{https://hub.harborframework.com/}{Harbor Hub} for Harbor.

\section{Additional Model and Plugin Interface Details}
\label{app:model}
This appendix supplements Section~\ref{sec:components} with model-parameter contracts, executor invocation semantics, and within-task concurrency constraints.

At configuration locking, \texttt{ModelSpec} validates the model identifier (\texttt{id}), API protocol (\texttt{chat}, \texttt{responses}, or \texttt{messages}, depending on the executor), reasoning effort (\texttt{reasoning.effort}), HTTP timeout (\texttt{timeout}), invocation time limit (\texttt{watchdog}), and vendor-specific fields (\texttt{extra}). Reasoning effort is encoded as the top-level field \texttt{reasoning\_effort} in Chat Completions and as a nested field in Responses, and is transmitted only when specified in configuration. \texttt{extra} accepts only keys allowlisted by the target executor and cannot override standard fields. With \texttt{AGEVAL\_STRICT\_MODEL\_CONTRACT} enabled, locking rejects YAML-only external plugins lacking a class-level model contract. At runtime, \texttt{openai-http} encodes tool definitions and message histories according to the locked protocol. It treats HTTP 408, 429, 499, and \texttt{watchdog} timeouts as retryable transport faults and other 4xx responses as non-retryable model configuration errors.

Task scripts invoke locked roles through \texttt{AgentSession.invoke()}, preserving the bound profile, executor, and workspace. The HTTP executor accepts \texttt{tools} and \texttt{messages} and returns \texttt{tool\_calls}. The task subprocess executes domain tools and appends results to the parent record via \texttt{record\_observation()}. The ACP executor ignores these two arguments, leaving the in-environment harness to manage tool calls from text prompts. Consequently, task scripts relying on HTTP tools or message-history interfaces must adapt their invocation when switching to ACP.

On executors declaring concurrent-session support (currently \texttt{openai-http} and ACP), \texttt{bounded\_gather} returns subtask results in input order and preserves completed parts upon timeout. \texttt{first\_success} cancels remaining unfinished calls once the first result satisfies the task-defined filter. Such filtering controls task flow only, while final PASS verdicts remain solely with the evaluator. Judge calls during grading run sequentially.

\input{sections/appendix-resume}

\section{Supported Benchmarks and Harnesses}
\label{app:inventory}
This appendix lists the benchmarks and harnesses adapted in ageval, supplementing Section~\ref{sec:hub}.

\subsection{Supported Benchmarks}
Table~\ref{tab:benchmarks} lists the adapted dataset versions and subsets across six domains: terminal and systems, software engineering, tool dialogue, information retrieval, knowledge questions, and scientific computing. The scopes of the Agents' Last Exam Docker-supported subset, the GAIA validation set, and the HLE-Verified text-only subset are noted in the table. Experimental configurations used in this paper appear in Appendix~\ref{app:exp-config}.

\begin{table}[htbp]
  \centering
  \caption{Benchmarks supported by ageval, grouped by domain. Task counts correspond to the adapted versions and subsets.}
  \label{tab:benchmarks}
  \small
  \begin{tabularx}{\textwidth}{@{}p{0.14\textwidth}p{0.24\textwidth}Xr@{}}
    \toprule
    \textbf{Domain} & \textbf{Benchmark} & \textbf{Tasks and data selection} & \textbf{Tasks} \\
    \midrule
    \multirow{4}{=}{\raggedright\textbf{Terminal and systems}} & Terminal-Bench 2.0 & Terminal operation & 89 \\
     & Terminal-Bench 3.0 & Terminal operation & 74 \\
     & Terminal-Bench 4.0 & Terminal operation & 66 \\
     & Agents' Last Exam & General Linux tasks (Docker-supported subset) & 99 \\
    \midrule[0.25pt]
    \multirow{3}{=}{\raggedright\textbf{Software engineering}} & Deep-SWE & Repository-level coding & 113 \\
     & NL2Repo-Bench & Repository implementation from natural-language specifications & 104 \\
     & SWE-Refactor-Bench & Whole-repository stack migration & 20 \\
    \midrule[0.25pt]
    \multirow{2}{=}{\raggedright\textbf{Tool dialogue}} & $\tau^3$-bench & Multi-turn service dialogue in airline, retail, and telecom & 278 \\
     & AutomationBench & Simulated cross-application workflows (official public task set) & 600 \\
    \midrule[0.25pt]
    \multirow{2}{=}{\raggedright\textbf{Information retrieval}} & GAIA & Tool-assisted question answering (validation split) & 165 \\
     & WideSearch & Information retrieval with collaborating agents & 200 \\
    \midrule[0.25pt]
    \raggedright\textbf{Knowledge questions} & Humanity's Last Exam & Knowledge questions (HLE-Verified text-only subset) & 573 \\
    \midrule[0.25pt]
    \raggedright\textbf{Scientific computing} & FrontierChallenge & Scientific computing & 97 \\
    \bottomrule
  \end{tabularx}
\end{table}

\subsection{Harnesses by Executor}
ageval connects harnesses through the ACP executor and dedicated executors (Table~\ref{tab:harnesses}). ACP connects command-line tools that support the protocol natively or via adapters, with verified examples including Codex CLI, Claude Code, pi, OpenCode, Grok, and Qoder. mini-SWE-agent, dsh, nooa, Terminus2, and OpenHands use dedicated executors. The table summarizes where each harness executes and how it is invoked. Task scripts can also call model APIs directly through \texttt{openai-http} or \texttt{anthropic-http} and manage tools and message histories themselves.

\begin{table}[htbp]
  \centering
  \caption{Harnesses, their executors, and execution methods.}
  \label{tab:harnesses}
  \small
  \begin{tabularx}{\textwidth}{@{}p{0.14\textwidth}p{0.25\textwidth}X@{}}
    \toprule
    \textbf{Executor} & \textbf{Harness} & \textbf{Execution} \\
    \midrule
    \texttt{acp} & ACP CLI harnesses & CLI runs in the environment; the parent communicates over ACP. \\
    \texttt{miniswe} & mini-SWE-agent & Model loop on the host; bash actions in the environment. \\
    \texttt{dsh} & DeepSeek Harness & SDK worker runs in the environment. \\
    \texttt{nooa} & NVIDIA OO Agents & Task-defined agent runs in the environment. \\
    \texttt{terminus-2} & Terminus2 & Model loop on the host; tmux runs in the environment. \\
    \texttt{openhands} & OpenHands Software Agent SDK & Model and tool interactions run in the Attempt environment. \\
    \bottomrule
  \end{tabularx}
\end{table}

\section{Detailed Experimental Configurations}
\label{app:exp-config}
This appendix details dataset versions, reasoning settings, metric definitions, and supplementary comparisons for Section~\ref{sec:exp-setup}. Unless noted otherwise, evaluated solver roles lock reasoning effort \texttt{xhigh}.

Both \texttt{pi} and \texttt{opencode} run online on Terminal-Bench 2 (\nolinkurl{official/terminal-bench-2@0.1.0}, 89 tasks). Under both harnesses, \texttt{glm-5.3} locks reasoning effort \texttt{high}, and the remaining models lock \texttt{xhigh}.

Deep-SWE (\nolinkurl{official/deep-swe@0.1.0}, 113 tasks) runs \texttt{miniswe} in Docker with a 600\,s per-command timeout and no cap on steps or cost. In the main table, \texttt{claude-opus-5-5} uses a hybrid of offline-rerun results on 17 audited tasks and the online baseline on the remaining 96 tasks. All other models use the \texttt{network: none} offline rerun with preinstalled dependencies and a package-repository allowlist. Both \texttt{gpt-6.1-sol} and \texttt{glm-5.3} use streaming Chat, locking \texttt{xhigh} and \texttt{high} reasoning respectively.

$\tau^3$-bench uses version \texttt{0.2.0-1016}, with 50, 114, and 114 tasks for \texttt{airline}, \texttt{retail}, and \texttt{telecom}. The service role locks \texttt{max} for \texttt{glm-5.3} on \texttt{retail} and \texttt{telecom} and for \texttt{deepseek-v4.1-flash} on \texttt{telecom}, while \texttt{qwen3.8-max} locks \texttt{xhigh} on \texttt{airline}. Both the user simulator and the judge role on applicable \texttt{retail} tasks use \texttt{deepseek-v4.1-flash} at \texttt{max} reasoning.

AutomationBench uses the official public set (\nolinkurl{official/automation-bench@0.1.0}, 600 tasks). The source run of \texttt{qwen4-max} covers 800 tasks, and the main table scores the same 600-task subset. HLE uses the HLE-Verified text-only subset (573 tasks), graded uniformly by \texttt{qwen3.7-max} (\texttt{effort=minimal}, 300\,s timeout). On HLE, \texttt{claude-opus-5-5} solves via \texttt{anthropic-http} with adaptive reasoning at the \texttt{max} tier and is still graded via \texttt{openai-http} calling \texttt{qwen3.7-max}.

\textbf{Metric definitions.} Each task and configuration uses one final settled outcome. The \emph{pass rate} is the share of tasks judged PASS among included tasks. \emph{Solver usage and cost} aggregate each task's effective settled record without accumulating same-task retries. Cost is computed from public API USD unit prices across input, output, and cached tokens, with DeepSeek priced at peak-hour rates. Cached tokens count as input and reasoning tokens count as output, and tasks without usage records are omitted from usage and cost totals. \emph{Coverage} is the share of tasks with valid usage records over total tasks. \emph{End-to-end time} takes each task's effective wall-clock duration covering environment preparation, solving, grading, and cleanup, reported as the per-task median. RQ1 additionally reports the median run-phase wall time.

\subsection{Solver-cost Pareto plots (list prices)}
\label{app:pareto-usd}
\begin{figure}[t]
  \centering
  \includegraphics[width=\textwidth]{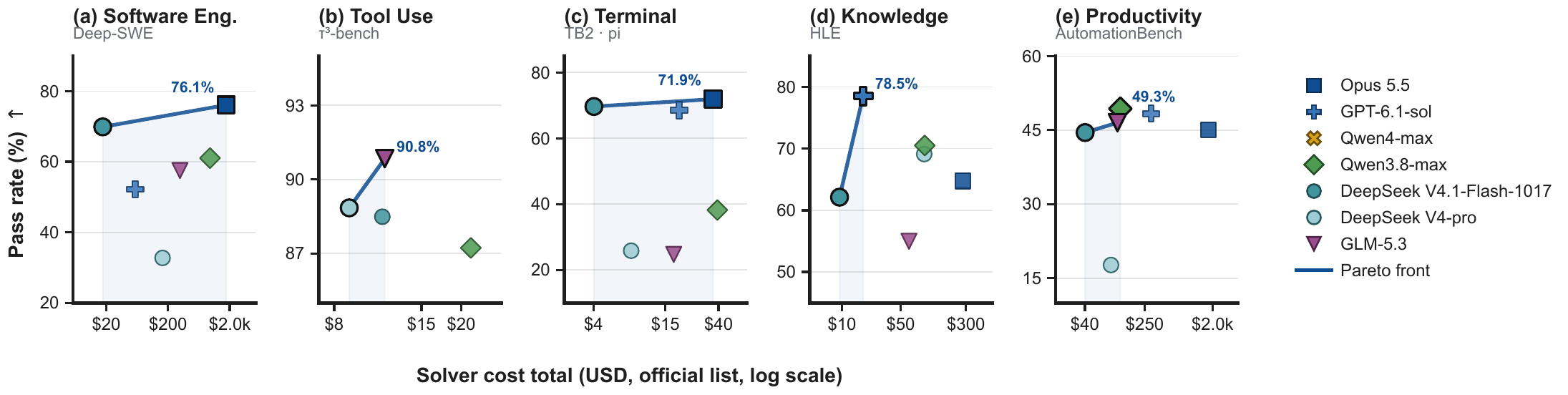}
  \caption{Solver cost totals (USD, official list prices, log-scale x-axis) versus pass rate. The five columns match Figure~\ref{fig:pareto-cost}, with the tool-use column summing solver costs across the three $\tau^3$-bench domains.}
  \label{fig:pareto-cost-usd}
\end{figure}

Figure~\ref{fig:pareto-cost-usd} shares the layout of Figure~\ref{fig:pareto-cost} but plots column-wide solver cost totals on the x-axis (USD, computed from 2026-11 public list prices with DeepSeek peak pricing as an upper bound). The overall fronts remain largely consistent with the output-token plots, while API unit-price differences reorder local rankings in the low-cost region (e.g., \texttt{deepseek-v4.1-flash} enters the Deep-SWE cost frontier owing to its lower unit price). Cost totals include only solver tokens and exclude grading models and the $\tau^3$-bench user simulator. Because \texttt{qwen4-max} has no public list price, it is omitted from the cost plots.

\subsection{Terminal-Bench 2 Task-Level Pass-Rate Comparison}
\textbf{Changing the harness flipped outcomes on 20--33 tasks per pair, with no statistically significant difference in overall pass rate (e.g., \texttt{qwen4-max} reaches 50.6\% with \texttt{pi} and 44.9\% with \texttt{opencode}, $p = 0.405$).} On TB2, each harness ran the same 89 tasks under identical models and reasoning effort (Table~\ref{tab:harness-pairs}). For \texttt{qwen3.8-max}, 17 tasks passed only with \texttt{pi} and 16 passed only with \texttt{opencode}, leaving total pass counts separated by one. The two-sided exact McNemar test examines only discordant tasks to test whether flips favor one harness. Across the five pairs, overall pass-rate gaps span 1.1--11.2 percentage points, with $p$ above 0.05 in every pair. Pooled across all five pairs, 60 tasks passed only with \texttt{pi} and 64 only with \texttt{opencode} (pooled $p = 0.788$).

\begin{table}[htbp]
  \centering
  \small
  \caption{Task-level pairs on Terminal-Bench 2 (matching the main-table scope, with all five pairs locking the same effort on both sides). The effort and pass-rate columns list \texttt{pi} first, and differences are \texttt{pi} minus \texttt{opencode} in percentage points. Counts list tasks passing under both harnesses, only \texttt{pi}, only \texttt{opencode}, or neither, in that order. Intervals are 95\% paired Wald confidence intervals. \emph{p} denotes a two-sided exact McNemar test for each model.}
  \label{tab:harness-pairs}
  \setlength{\tabcolsep}{3pt}
  \begin{tabular}{@{}llrrrrcr@{}}
    \toprule
    Model & Effort & Tasks & pi (\%) & opencode (\%) & Diff. and 95\% CI & Counts & $p$ \\
    \midrule
    deepseek-v4.1-flash-1017 & xhigh / xhigh & 89 & 69.7 & 65.2 & +4.5 [-5.3, +14.3] & 50 / 12 / 8 / 19 & 0.503 \\
    qwen3.8-max & xhigh / xhigh & 89 & 38.2 & 37.1 & +1.1 [-11.5, +13.8] & 17 / 17 / 16 / 39 & 1.000 \\
    deepseek-v4-pro & xhigh / xhigh & 89 & 25.8 & 30.3 & -4.5 [-15.2, +6.3] & 13 / 10 / 14 / 52 & 0.541 \\
    glm-5.3 & high / high & 89 & 24.7 & 36.0 & -11.2 [-21.8, -0.7] & 15 / 7 / 17 / 50 & 0.064 \\
    qwen4-max & xhigh / xhigh & 89 & 50.6 & 44.9 & +5.6 [-4.9, +16.1] & 31 / 14 / 9 / 35 & 0.405 \\
    \bottomrule
  \end{tabular}
\end{table}

\subsection{Terminal-Bench 2 Tool Calls and Run-Phase Wall Time}
Table~\ref{tab:tb2-tools-time} details the mean tool calls per task and median run-phase wall time across the five matched-effort pairs in RQ1 (89 tasks per pair, with wall time taken as the per-task median over each Attempt's run phase).

\begin{table}[htbp]
  \centering
  \small
  \caption{Mean tool calls per task and median run-phase wall time (seconds) across the five matched-effort Terminal-Bench 2 pairs (89 tasks).}
  \label{tab:tb2-tools-time}
  \setlength{\tabcolsep}{4pt}
  \begin{tabular}{@{}lcrrrr@{}}
    \toprule
    Model & Effort & \texttt{pi} calls & \texttt{opencode} calls & \texttt{pi} median (s) & \texttt{opencode} median (s) \\
    \midrule
    deepseek-v4.1-flash-1017 & xhigh & 26.5 & 24.5 & 361 & 282 \\
    qwen3.8-max & xhigh & 23.1 & 12.0 & 784 & 1,760 \\
    deepseek-v4-pro & xhigh & 18.0 & 10.9 & 453 & 1,793 \\
    glm-5.3 & high & 20.0 & 12.2 & 392 & 1,364 \\
    qwen4-max & xhigh & 20.6 & 12.9 & 1,069 & 2,236 \\
    \bottomrule
  \end{tabular}
\end{table}

\subsection{HumanEval Secondary Comparison}
As a secondary cross-harness comparison for RQ1, we compare pass rates of three models under \texttt{pi} and \texttt{opencode} on the 164 official HumanEval \citep{humaneval} tasks. Absolute pass-rate gaps span 0.7--6.1 percentage points (Table~\ref{tab:humaneval}).

\begin{table}[htbp]
  \centering
  \small
  \caption{Secondary cross-harness comparison on HumanEval (pass rates, \%, official 164 tasks).}
  \label{tab:humaneval}
  \setlength{\tabcolsep}{4pt}
  \begin{tabular}{@{}lrr@{}}
    \toprule
    Model & pi (\%) & opencode (\%) \\
    \midrule
    qwen3.8-max & 100.0 & 98.2 \\
    deepseek-v4-pro & 97.0 & 96.3 \\
    MiniMax-M2.7 & 92.1 & 86.0 \\
    \bottomrule
  \end{tabular}
\end{table}

\subsection{Interruption Recovery Comparison: Configuration and Statistical Definitions}
\label{app:recovery}
This group is a set of self-built long-horizon tasks with injected faults that isolates interruption recovery, and it does not enter the capability comparison in the upper region of Table~\ref{tab:main}; its summary forms the lower region of that table. The public Hub release is \texttt{official/long-horizon-recovery@0.1.1}. Its nine instances are \texttt{lh\{16,32,48\}-\allowbreak\{json-parser,\allowbreak kv-store,\allowbreak csv-query\}}, formed by three difficulty tiers and three topics. Each instance carries 10, 20, or 30 acceptance cases released one at a time, so the next case appears only after the previous one passes. Grading uses 24 additional cases withheld from the agent during solving. The model is \texttt{deepseek-v4.1-flash} (\texttt{reasoning.effort=high}, \texttt{api=chat}), the harness is \texttt{miniswe} 2.4.6, and the environment is Docker with the solving phase offline. The model service comes from two independent deployments of the same model, used to raise concurrency. The three variants of a unit run and pair within one deployment, and pairing never crosses deployments.

The proxy returns 503 before forwarding, so injected faults consume no upstream tokens. Random draws are indexed by (seed, instance, fault condition, ordinal), which aligns fault positions across variants of the same seed. The request count accumulates across reruns and is never reset, so a from-scratch variant can still pass through without a fault. Request-level retries are zeroed at both the client and the harness (\texttt{num\_retries=0}, tenacity stopping after the first attempt), while task-level recovery is handled by an external controller. Without zeroing, lower layers absorb the 503 and the task never interrupts. Each campaign allows at most 5 reruns and 1,800 seconds in total, and a run that exceeds the cap without settling stays in the denominator.

Fixed-depth checkpoints are defined by the number of revealed acceptance cases. The target is round(depth $\times$ the instance's case count), so 20\%, 50\%, and 80\% correspond to cases 2, 5, and 8 for lh16, cases 4, 10, and 16 for lh32, and cases 6, 15, and 24 for lh48. The proxy parses the conversation of each request and takes the highest revealed case number. The first request whose revealed count reaches the target is not forwarded and returns 503. Each run record is injected once, and the proxy restores that state from its ledger after a restart, so later reruns meet no fault. All three depths trigger in 45 of 45 runs per variant, with no untriggered run and no run that exhausts the rerun cap without settling.

The fixed-probability group includes 225 units and 675 campaigns, and the fixed-depth group includes 135 units and 405 campaigns. Measured over the actual cumulative consumption of all campaigns, A saves 27.6\% of tokens and 29.0\% of wall-clock time relative to B, and 26.5\% and 63.1\% relative to C. Paired token savings on the two deployments are 20.8\% (146 pairs) and 31.2\% (214 pairs).

The Jobs view on the \href{https://ageval.zjureal.com/datasets/official\%2Flong-horizon-recovery}{Hub dataset page} exposes the terminal Attempts and their trajectories for A and B under version 0.1.0. The \href{https://ageval.zjureal.com/v1/packages/official/long-horizon-recovery/by-digest/sha256:b0159e22232447a1d78deecef2c2c2425e20daa984c40b1b1651e5ad67e02f93/content}{release archive} contains the full 1,080-campaign census, traces across rounds including Harbor trials, the retained request ledgers, and scripts for fault injection, execution, and recomputing the reported statistics.

The text and Figure~\ref{fig:recovery}(b) compute resource savings separately for tokens and wall-clock time. Let $\Sigma_{\mathrm{A}}$ and $\Sigma_{\mathrm{B}}$ denote the cumulative resource consumption of variants A and B over included pairs, with the saving rate defined as $1 - \Sigma_{\mathrm{A}} / \Sigma_{\mathrm{B}}$. This equals a weighted mean of per-pair savings weighted by B's consumption, giving higher weight to larger campaigns. Each pair shares the same instance, fault condition, seed, and deployment, and unsettled runs count their actual consumption. Table~\ref{tab:recovery-dispersion} resamples these pairs with replacement 2,000 times and recomputes the saving rate each time. Standard error (SE) is the standard deviation of the resampled values, and the 95\% interval takes the 2.5th and 97.5th percentiles. Under every fault-injected condition, the 95\% token-saving interval lies strictly above 0, whereas the no-fault interval crosses 0. Unweighted per-pair saving rates are sensitive to small denominators, dropping as low as $-182\%$ in individual pairs.

\begin{table}[htbp]
  \centering
  \small
  \caption{Token savings of variant A over variant B and their uncertainty. Pairs sharing an instance, fault condition, seed, and deployment are resampled with replacement 2,000 times, keeping actual consumption of unsettled runs. Standard error (SE) is the standard deviation of the resampled saving rates and corresponds to the token error bars in Figure~\ref{fig:recovery}(b). The 95\% interval takes the 2.5th and 97.5th percentiles. Saving rate, SE, and the 95\% interval are all in percent.}
  \label{tab:recovery-dispersion}
  \setlength{\tabcolsep}{4pt}
  \begin{tabular}{@{}lrrrr@{}}
    \toprule
    Fault condition & Paired $n$ & Saving rate & SE & 95\% interval \\
    \midrule
    No-fault control & 45 & $-2.3$ & 5.5 & $-14.2$ -- 7.3 \\
    $p = 2\%$ & 45 & 25.3 & 9.5 & 4.2 -- 41.2 \\
    $p = 3\%$ & 45 & 35.8 & 6.7 & 21.1 -- 47.4 \\
    $p = 6\%$ & 45 & 40.0 & 5.2 & 28.8 -- 48.8 \\
    $p = 10\%$ & 45 & 19.4 & 7.5 & 2.9 -- 32.5 \\
    Fixed depth 20\% & 45 & 14.6 & 7.0 & 0.3 -- 27.6 \\
    Fixed depth 50\% & 45 & 27.0 & 8.6 & 8.5 -- 41.3 \\
    Fixed depth 80\% & 45 & 42.8 & 4.8 & 32.9 -- 51.3 \\
    \bottomrule
  \end{tabular}
\end{table}

\input{sections/appendix-fail-attribution.tex}

%% file: sections/appendix-resume.tex
\section{Core Mechanism Algorithms}
\label{app:algorithms}

\subsection{Plugin Resolution and Configuration Locking}
\label{app:lock}
Algorithm~\ref{alg:lock} gives the full pseudocode for the configuration-locking procedure in Section~\ref{sec:plugins}. Core resolves the merged configuration $P$ into bindings $G$, selecting one implementation per exclusive slot and ordering chain-slot extensions for each profile. It then collects capabilities of exported services and verifies \texttt{inject} dependencies, task environment requirements, and the executor's model contract. Once all checks pass, Core produces the locked configuration $\Lambda$ and its digest. Any failed check immediately aborts launch.

\begin{algorithm}[H]
  \caption{Resolve plugin slots, verify capabilities and model contracts, and lock the configuration before execution.}
  \label{alg:lock}
  \small
\begin{verbatim}
lock_config(task, profiles, reg):
  cfg = merge_validate(task, profiles)
  bindings = {}
  for r in cfg.profiles:
    g = init_graph(r)
    for s in ALL_SLOTS:
      if is_exclusive(s):
        g.win[s] = pick_one(reg, s, r)
      else:
        g.chain[s] = order_chain(reg, s, r)
    svc = export_services(g, reg)
    for (p, k, req) in injects(g, reg):
      assert k in svc and req <= Cap(svc[k])
    assert task.req_env <= Cap(svc["env"])
    check_model(r.model, g.win["executor"])
    bindings[r.id] = serialize(g)
  return freeze_digest(cfg, bindings)
\end{verbatim}
\end{algorithm}

\subsection{Interruption Recovery}
\label{app:resume}
Algorithm~\ref{alg:resume} shows the fixed-configuration case of Section~\ref{sec:durability}, in which $A$ continues under $\Lambda_A$. If the original environment is idle and its \texttt{nonce} matches, Core first adopts an exit record that matches an unfinished tool call. If no record matches, Core checks whether the environment cursor aligns with the latest recovery point in the log. When the environment must be rebuilt, Core first redoes the recorded system setup actions and then restores the file snapshot $C_k$ of the selected $D_k$.

\begin{algorithm}[H]
  \caption{Reuse the original environment or restore a checkpoint based on the activity log to continue the same Attempt.}
  \label{alg:resume}
  \small
\begin{verbatim}
resume(attempt, lock):
    log = read_activity(attempt)
    check_eligibility(attempt, log, lock)
    env = probe_and_wait_if_busy(attempt)
    if env.busy:
        return deferred
    nonce_ok = env.nonce == log.nonce
    same_env = env.idle and nonce_ok
    if same_env and matches_exit(env, log):
        attach_and_adopt_exit(env, log)
    elif same_env and cursor_matches(env, log):
        attach(env)
    else:
        rebuild_and_restore(log)
    continue_attempt(attempt, log)
\end{verbatim}
\end{algorithm}

%% file: sections/appendix-fail-attribution.tex
\section{Failure Modes and Archived Evidence}
\label{app:fail-attribution}
This appendix provides the underlying breakdowns for the failure-trajectory analysis in Section~\ref{sec:rq3}, organized by termination events and Deep-SWE grading subscores.

Table~\ref{tab:failure-evidence} summarizes termination-event evidence for RQ3. TB2 distinguishes verification failure after normal termination, ACP timeout, and call cancellation by the solver role's termination event, where ACP timeout includes idle timeout. AutomationBench uses the 600 tasks of the official public set and determines step exhaustion from the termination reason in the operation record.

\begin{table}[htbp]
  \centering
  \small
  \caption{Failure process by model and configuration. TB2 denotes Terminal-Bench 2, and ACP denotes Agent Client Protocol. The denominator is the number of failed tasks of the corresponding configuration, except the AutomationBench row, which uses the number of zero-score failures.}
  \label{tab:failure-evidence}
  \setlength{\tabcolsep}{4pt}
  \begin{tabularx}{\textwidth}{@{}llX@{}}
    \toprule
    Model & Configuration & Failure evidence \\
    \midrule
    claude-opus-5-5 & TB2 $\cdot$ pi & 18/25 verification fail after normal end, 7/25 ACP timeout \\
    gpt-6.1-sol & TB2 $\cdot$ pi & 28/28 verification fail after normal end \\
    qwen3.8-max & TB2 $\cdot$ opencode & 30/56 ACP timeout, 11/56 call cancellation, 11/56 verification fail after normal end \\
    deepseek-v4-pro & TB2 $\cdot$ opencode & 21/62 ACP timeout, 19/62 call cancellation, 20/62 verification fail after normal end \\
    deepseek-v4.1-flash-1017 & TB2 $\cdot$ pi & 26/27 verification fail after normal end, 1/27 call cancellation \\
    glm-5.3 & AutomationBench & 39/52 among zero-score FAILs exhausted step budget \\
    qwen4-max & TB2 $\cdot$ pi & 36/44 verification fail after normal end, 4/44 ACP timeout, 4/44 call cancellation \\
    \bottomrule
  \end{tabularx}
\end{table}

Table~\ref{tab:fail-attribution-swe} classifies the tasks finally judged \texttt{FAIL} on Deep-SWE in Table~\ref{tab:main} by scoring outcome. For tasks with a non-empty patch and valid subscores, it counts tasks that pass part of the target tests, pass none of them, and pass all targets while introducing regressions in previously passing tests. Empty patches, grading timeouts, and cases without valid subscores fall under other.

\begin{table}[htbp]
  \centering
  \small
  \caption{Distribution of tasks finally judged \texttt{FAIL} on Deep-SWE. Each model is evaluated on 113 tasks. The 113 tasks of \texttt{claude-opus-5-5} consist of 17 offline re-audited tasks and 96 online-baseline tasks, and the other models all use the offline rerun.}
  \label{tab:fail-attribution-swe}
  \setlength{\tabcolsep}{3pt}
  \begin{tabular}{@{}lrrrrr@{}}
    \toprule
    Model & Total FAIL & Partial target pass & All targets failed & All targets pass, regression & Other \\
    \midrule
    claude-opus-5-5 & 27 & 15 & 0 & 4 & 8 \\
    gpt-6.1-sol & 54 & 36 & 10 & 8 & 0 \\
    qwen3.8-max & 44 & 31 & 5 & 7 & 1 \\
    deepseek-v4-pro & 76 & 59 & 9 & 7 & 1 \\
    deepseek-v4.1-flash-1017 & 34 & 18 & 7 & 9 & 0 \\
    glm-5.3 & 48 & 31 & 8 & 8 & 1 \\
    qwen4-max & 37 & 20 & 9 & 8 & 0 \\
    \bottomrule
  \end{tabular}
\end{table}

%% file: custom.bib
@inproceedings{swebench,
  title = {{SWE-bench}: Can Language Models Resolve Real-World {GitHub} Issues?},
  author = {Jimenez, Carlos E. and Yang, John and Wettig, Alexander and Yao, Shunyu and Pei, Kexin and Press, Ofir and Narasimhan, Karthik},
  booktitle = {The Twelfth International Conference on Learning Representations (ICLR)},
  year = {2024},
  url = {https://openreview.net/forum?id=VTF8yNQM66}
}

@inproceedings{taubench,
  title = {{$\tau$-bench}: A Benchmark for Tool-Agent-User Interaction in Real-World Domains},
  author = {Yao, Shunyu and Shinn, Noah and Razavi, Pedram and Narasimhan, Karthik},
  booktitle = {The Thirteenth International Conference on Learning Representations (ICLR)},
  year = {2025},
  url = {https://arxiv.org/abs/2406.12045}
}

@inproceedings{terminalbench,
  title = {{Terminal-Bench}: Benchmarking Agents on Hard, Realistic Tasks in Command Line Interfaces},
  author = {Merrill, Mike A. and Shaw, Alexander G. and Carlini, Nicholas and Li, Boxuan and Raj, Harsh and Bercovich, Ivan and Shi, Lin and Shin, Jeong Yeon and Walshe, Thomas and Buchanan, E. Kelly and others},
  booktitle = {The Fourteenth International Conference on Learning Representations (ICLR)},
  year = {2026},
  url = {https://arxiv.org/abs/2601.11868}
}

@inproceedings{multiagentbench,
  title = {{MultiAgentBench}: Evaluating the Collaboration and Competition of {LLM} Agents},
  author = {Zhu, Kunlun and Du, Hongyi and Hong, Zhaochen and Yang, Xiaocheng and Guo, Shuyi and Wang, Zhe and Wang, Zhenhailong and Qian, Cheng and Tang, Xiangru and Ji, Heng and You, Jiaxuan},
  booktitle = {Proceedings of the 63rd Annual Meeting of the Association for Computational Linguistics (Volume 1: Long Papers)},
  year = {2025},
  month = jul,
  pages = {8580--8622},
  publisher = {Association for Computational Linguistics},
  doi = {10.18653/v1/2025.acl-long.421},
  url = {https://aclanthology.org/2025.acl-long.421/}
}

@inproceedings{agentcompass,
  title = {{AgentCompass}: A Unified Evaluation Infrastructure for Agent Capabilities},
  author = {Zhu, Dongsheng and Jiang, Shufan and Tian, Wenhui and Shang, Zixin and Zhou, Peiheng and Liang, Tianhao and Li, Mo and Li, Qingqiu and Liu, Shudong and Li, Zonglin and Wu, Liwei and Ding, Zichen and Yang, Bowen and Li, Zehao and Wu, Zhenyu and Xu, Jun and Wang, Zun and Zhang, Songyang and Yuan, Dingbo and Ma, Zerun and Chen, Kai},
  booktitle = {Proceedings of the 2026 Conference on Empirical Methods in Natural Language Processing: System Demonstrations},
  year = {2026},
  month = oct,
  pages = {253--263},
  publisher = {Association for Computational Linguistics},
  doi = {10.18653/2026.emnlp-demos.25},
  url = {https://aclanthology.org/2026.emnlp-demos.25/}
}

@inproceedings{sweagent,
  title = {{SWE-agent}: Agent-Computer Interfaces Enable Automated Software Engineering},
  author = {Yang, John and Jimenez, Carlos E. and Wettig, Alexander and Lieret, Kilian and Yao, Shunyu and Narasimhan, Karthik and Press, Ofir},
  booktitle = {Advances in Neural Information Processing Systems (NeurIPS)},
  volume = {37},
  pages = {50528--50652},
  year = {2024},
  doi = {10.52202/079017-1601},
  url = {https://arxiv.org/abs/2405.15793}
}

@article{hle,
  title = {A Benchmark of Expert-Level Academic Questions to Assess {AI} Capabilities},
  author = {Phan, Long and Gatti, Alice and Li, Nathaniel and Khoja, Adam and Kim, Ryan and Ren, Richard and Hausenloy, Jason and Zhang, Oliver R. and Mazeika, Mantas and Hendrycks, Dan and others},
  journal = {Nature},
  volume = {649},
  number = {8099},
  pages = {1139--1146},
  year = {2026},
  doi = {10.1038/s41586-025-09962-4}
}

@article{hle-verified,
  title = {{HLE-Verified}: A Systematic Verification and Structured Revision of {Humanity's Last Exam}},
  author = {Zhai, Weiqi and Wang, Zhihai and Wang, Jinghang and Yang, Boyu and Li, Xiaogang and Xu, Xander and Wang, Bohan and Wang, Peng and Wu, Xingzhe and Li, Anfeng and others},
  journal = {arXiv preprint arXiv:2602.13964},
  year = {2026},
  url = {https://arxiv.org/abs/2602.13964}
}

@article{deepswe,
  title = {{DeepSWE}: Measuring Frontier Coding Agents on Original, Long-Horizon Engineering Tasks},
  author = {Huang, Wenqi and Lee, Charley and Tng, Leonard and Ge, Serena},
  journal = {arXiv preprint arXiv:2607.07946},
  year = {2026},
  url = {https://arxiv.org/abs/2607.07946}
}

@article{automationbench,
  title = {{AutomationBench}},
  author = {Shepard, Daniel and Salimans, Robin},
  journal = {arXiv preprint arXiv:2604.18934},
  year = {2026},
  url = {https://arxiv.org/abs/2604.18934}
}

@article{humaneval,
  title = {Evaluating Large Language Models Trained on Code},
  author = {Chen, Mark and Tworek, Jerry and Jun, Heewoo and Yuan, Qiming and Pinto, Henrique Ponde de Oliveira and Kaplan, Jared and Edwards, Harri and Burda, Yuri and Joseph, Nicholas and Brockman, Greg and others},
  journal = {arXiv preprint arXiv:2107.03374},
  year = {2021},
  url = {https://arxiv.org/abs/2107.03374}
}

@article{harbor-adapters,
  title = {{Harbor Adapters and Harbor-Index}: Infrastructure and a Curated Meta-Dataset for Large-Scale Agentic Evaluation},
  author = {Shi, Lin and Lin, Haowei and Zhu, Zixuan and others},
  journal = {arXiv preprint arXiv:2609.04298},
  year = {2026},
  url = {https://arxiv.org/abs/2609.04298}
}

@article{reliabilitybench,
  title = {{ReliabilityBench}: Evaluating {LLM} Agent Reliability Under Production-Like Stress Conditions},
  author = {Gupta, Aayush},
  journal = {arXiv preprint arXiv:2601.06112},
  year = {2026},
  url = {https://arxiv.org/abs/2601.06112}
}

@article{session-crash-recovery,
  title = {Measuring Session State Recovery for Crashed {LLM} Agents},
  author = {Suneja, Sahil and Ju, Evaline and Iyer, Maia and Steinder, Malgorzata and Oliveira, Fabio},
  journal = {arXiv preprint arXiv:2612.00477},
  year = {2026},
  url = {https://arxiv.org/abs/2612.00477}
}

@misc{ageval,
  title = {{ageval}: A Composable Framework for Evaluating Agents on Long-Running Tasks},
  author = {{ZJU-REAL}},
  year = {2026},
  howpublished = {Open-source repository},
  url = {https://github.com/ZJU-REAL/ageval}
}

@misc{harbor,
  title = {{Harbor}: Agent Evaluation Framework and Documentation},
  author = {{Harbor Contributors}},
  year = {2026},
  howpublished = {Official documentation and repository},
  url = {https://docs.harborframework.com/},
  urldate = {2026-10-15}
}

@misc{inspect,
  title = {{Inspect AI}: An Open-Source Framework for Large Language Model Evaluations},
  author = {{UK AI Security Institute}},
  year = {2026},
  howpublished = {Official documentation},
  url = {https://inspect.aisi.org.uk/},
  urldate = {2026-10-15}
}

@misc{inspect-checkpoint,
  title = {{Inspect AI}: Agent Checkpointing},
  author = {{UK AI Security Institute}},
  year = {2026},
  howpublished = {Official documentation},
  url = {https://inspect.aisi.org.uk/checkpointing.html},
  urldate = {2026-10-26}
}

@misc{evalscope,
  title = {{EvalScope}: A Framework for Model and Agent Evaluation (v1.8.1)},
  author = {{EvalScope Contributors}},
  year = {2026},
  howpublished = {Official documentation},
  url = {https://evalscope.readthedocs.io/en/v1.8.1/},
  urldate = {2026-10-14}
}

@misc{acp,
  title = {{Agent Client Protocol}},
  author = {{Agent Client Protocol Contributors}},
  year = {2026},
  howpublished = {Official specification},
  url = {https://agentclientprotocol.com/},
  urldate = {2026-10-14}
}

@misc{daytona,
  title = {{Daytona}: Cloud Sandbox Infrastructure},
  author = {{Daytona}},
  year = {2026},
  howpublished = {Official documentation},
  url = {https://www.daytona.io/docs/en/},
  urldate = {2026-10-14}
}

@misc{opensandbox,
  title = {{OpenSandbox}: Sandbox Lifecycle and Execution {APIs}},
  author = {{OpenSandbox Contributors}},
  year = {2026},
  howpublished = {Official repository and documentation},
  url = {https://github.com/opensandbox-group/OpenSandbox},
  urldate = {2026-10-14}
}

@misc{pi-harness-083,
  title = {{Pi} 0.83.0: Coding Agent Harness},
  author = {{Earendil Works}},
  year = {2026},
  howpublished = {Open-source repository},
  url = {https://github.com/earendil-works/pi}
}

@misc{opencode-harness-11812,
  title = {{OpenCode} 1.18.12: Open-Source Coding Agent},
  author = {{OpenCode Contributors}},
  year = {2026},
  howpublished = {Open-source repository},
  url = {https://github.com/anomalyco/opencode}
}

@misc{terminalbench-four,
  title = {{Terminal-Bench 4.0}},
  author = {Marten, Ryan},
  year = {2026},
  howpublished = {Official benchmark release notes},
  url = {https://www.tbench.ai/news/terminal-bench-4-0},
  urldate = {2026-10-26}
}

@misc{long-running-agents,
  title = {Effective Harnesses for Long-Running Agents},
  author = {{Anthropic}},
  year = {2025},
  howpublished = {Engineering article},
  url = {https://www.anthropic.com/engineering/effective-harnesses-for-long-running-agents},
  urldate = {2026-10-26}
}

@misc{pi-durable,
  title = {{Pi Durable}},
  author = {{Earendil Engineering}},
  year = {2026},
  howpublished = {Engineering article},
  url = {https://earendil.com/posts/pi-durable/},
  urldate = {2026-10-26}
}
